\ifdefined\XeTeXrevision\else\pdfoutput=1\fi
\documentclass[11pt]{lynnreal}
\usepackage{amsmath,amssymb,booktabs,tabularx,array,float,needspace}
\microtypesetup{expansion=false}

\newcommand{\omni}{LynnReal-Omni 2.0}

\newcommand{\E}{\mathbb{E}}
\newcommand{\mse}{\operatorname{MSE}}

\graphicspath{{figures/}}
\hypersetup{
  pdftitle={LynnReal-Omni 2.0: Scaling Agentic Multimodal Video Models with a Director LLM for 1080p Film Production and World Interaction},
  pdfauthor={LynnReal AI}
}
\title{{\fontsize{14.5}{18}\selectfont LynnReal-Omni 2.0: Scaling Agentic Multimodal Video Models with a Director LLM for 1080p Film Production and World Interaction}}
\author{\centering \textbf{LynnReal AI*}}
\contribution[*]{LynnReal-Omni 2.0 contributors are listed at the end of the report.}
\date{December 2026}
\lynndata[Version]{Technical report; December 2026}
\lynndata[Code\&Model\&Demo]{\url{https://github.com/LynnReal-AI/LynnReal}}

\abstract{
Long-form audiovisual video production requires both narrative planning and fine-grained visual-acoustic synthesis, which neither standalone language models nor diffusion transformers achieve alone. We introduce \textbf{\omni{}}, an agentic multimodal video framework for native 1080p film production and world interaction. For planning, \textbf{Omni-Agent} adapts a community post-trained Qwen3.8-27B checkpoint via SFT and RLOO into our 27B \textbf{Omni-Director}, handling visual grounding, storyboarding, white-box 3D authoring, and closed-loop diffusion tool calling. For rendering, our 32B 50-block \textbf{Omni-Base} and 27B 42-block \textbf{Omni-Flash} share one end-to-end multimodal diffusion pipeline across text, image/video/audio references, body and hand pose, white-box 3D proxies, editing, native first-pass restoration, and bidirectional streaming with simulated history-error replay. Paired Reference-DINO bounding-box supervision, inverse-CFG training, and a T2V anchor mixture stabilize scaling and suppress pose and proxy leakage. To reach native HD without multi-step overhead, \textbf{Omni-Refiner} upgrades 756p drafts to 1080p in one forward pass while repairing white-box, pose, hand, and structural defects. A unified TDM and motion-region DMD distillation recipe accelerates both models, with Omni-Flash reaching 0.479\,s latency on one H100 using a 3-step LoRA and Light-VAE, while aligning Omni-Director as the DiT's shared text encoder enables single-laptop deployment. Trained on $\approx$190\,TB of curated multimodal data and native-1080p repair pairs, Omni-Base ranks first on 432 WorldDraft conditions (\textbf{66.81} overall, \textbf{82.64} realization, \textbf{78.44} persistence, \textbf{18.77} leakage), improves editing, reference generation, restoration, and visual reasoning, and directs a 12-shot, 120-second film. With bidirectional streaming and a 2B stereoscopic diffusion model, the system also supports interactive binocular 3D viewing on XR/VR displays.
}

\begin{document}
\maketitle
\clearpage
{\linespread{0.93}\selectfont\tableofcontents}
\clearpage

\begin{figure}[!ht]
\centering
\includegraphics[width=\linewidth]{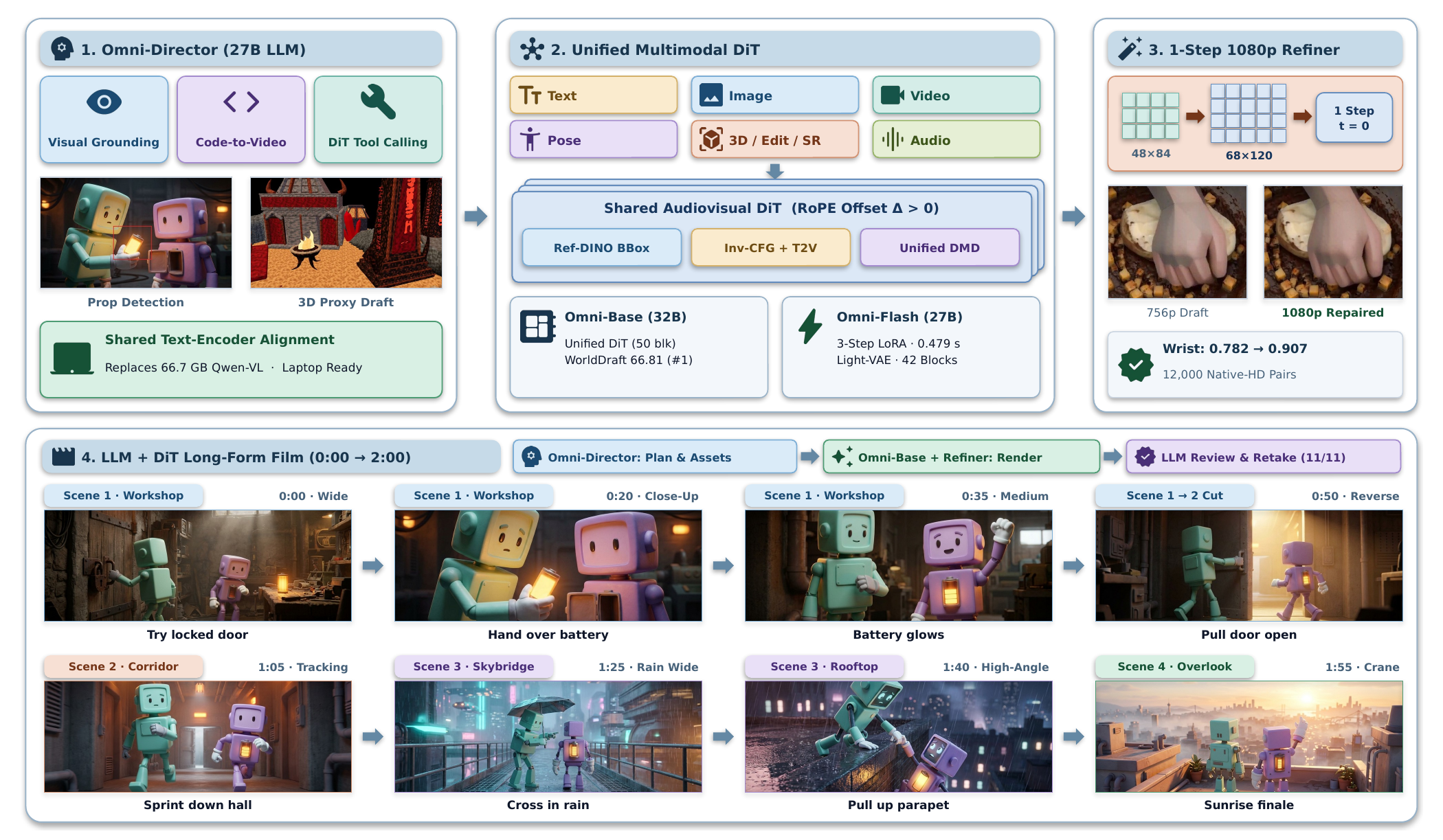}
\caption{\textbf{Overview of \omni{}.} (1) \textbf{Omni-Agent} (\textbf{Omni-Director}, 27B) strengthens visual localization, storyboarding, code-to-video white-box drafting, and diffusion tool calling, while shared text-encoder alignment adapts Omni-Director directly as the DiT's text encoder for single-laptop deployment. (2) \textbf{Omni-Base} (32B) and \textbf{Omni-Flash} (27B) unify multimodal inputs in a single audiovisual DiT with stable scaling, unified distillation, and bidirectional streaming. (3) \textbf{Omni-Refiner} lifts 756p drafts to native 1080p in one forward pass while repairing white-box, pose, hand, and general structural artifacts. (4) Closed-loop \textbf{LLM + DiT} long-form film production: Omni-Director plans multi-scene storyboards, prepares reference assets and white-box proxies, invokes Omni-Base and Omni-Refiner to render each shot, and reviews continuity across cuts (illustrated by a 2-minute, 4-scene short film with consistent cast, prop state, and camera transitions).}
\label{fig:overview}
\end{figure}

\section{Introduction}
\label{sec:intro}

Recent advances in video diffusion transformers~\citep{ho2022video,blattmann2023align,polyak2024movie,yang2024cogvideox,kong2024hunyuanvideo,wan2025,hacohen2026ltx} have dramatically improved short-clip photorealism, yet scaling video generation to coherent, multi-minute audiovisual storytelling remains an open scientific and systems challenge. Fundamentally, high-quality long-form video production cannot be solved by either a large language model (LLM) or a video diffusion transformer (DiT) alone. On one hand, modern multimodal LLMs~\citep{openai2024gpt4o,reid2024gemini15,anthropic2025claude4,openai2026gpt6astra} excel at long-horizon narrative planning, script decomposition, causal state tracking, and programmatic scene authoring, yet they lack the continuous generative prior required to synthesize photorealistic high-definition frames or temporally synchronized audio. On the other hand, video DiTs excel at fine-grained visual and acoustic rendering, yet they lack explicit narrative reasoning and compositional planning; attempting to generate multi-minute continuous footage directly inside a single diffusion pass incurs prohibitive quadratic attention latency, rapidly exhausts GPU memory, and suffers from progressive identity, lighting, and plot drift~\citep{huang2025self,lu2025rewardforcing,cui2025self}.

In \textbf{LynnReal-Omni 1.0}~\citep{mao2026lynnreal}, we demonstrated the promise of bridging agentic scene construction with a unified multimodal diffusion renderer. \textbf{\omni{}} extends this design into a unified \textbf{DiT--LLM framework} targeting both native 1080p long-form film production and stereoscopic world interaction (Figure~\ref{fig:overview}). To avoid asking a monolithic diffusion model to generate an entire film from a single text prompt, we first train a dedicated director LLM, \textbf{Omni-Director}, with enhanced visual grounding, multi-shot storyboarding, executable scene and white-box 3D asset authoring, and closed-loop diffusion tool calling. Acting as the cognitive planner, the director decomposes a long-form narrative into manageable shots, prepares explicit visual assets—character references, keyframes, poses, and editable white-box 3D proxies—invokes the diffusion renderer through structured tool calls, inspects rendered outputs, and triggers targeted retakes when continuity breaks. Making this LLM--DiT workflow effective places a reciprocal demand on the diffusion model: the DiT must natively accept and reconcile \textbf{arbitrary multimodal inputs}—text, ordered images, video references, body and hand pose, white-box 3D geometry, speaker audio, editing sources, degraded clips, and bounded streaming history—within one coherent latent interface.

Realizing this synergistic LLM--DiT pipeline at production quality requires resolving five tightly coupled technical bottlenecks simultaneously:

\noindent (1) \textbf{Insufficient visual-generation grounding and tool-calling reliability in compact multimodal LLMs.} While compact off-the-shelf multimodal LLMs can draft scripts or generic prompts, they struggle with precise spatial localization, executable code-to-video scene authoring across Manim, PRISM, and editable 3D white-box proxies, and closed-loop verification of rendered video clips. Without a compact director LLM explicitly trained to prepare visual assets, invoke diffusion tools, and audit cross-cut prop and cast continuity, multi-minute stories fragment across shots.

\noindent (2) \textbf{Multimodal conditioning interference and control leakage in unified DiTs.} Equipping a single diffusion transformer to honor every modality authored by the director LLM—T2V, image/video references, body/hand pose, white-box 3D proxies, audio references, editing, low-level restoration, and bidirectional streaming—introduces acute multi-task interference. When aligned structural controls dominate training, the denoiser shortcuts motion synthesis and leaks raw skeleton lines or gray proxy geometry directly into RGB outputs, as observed in commercial systems such as Seedance 2.0 and base MiniMax-H3~\citep{minimax2026h3}, while frame-uniform flow losses under-supervise small yet perceptually decisive regions such as hands and faces.

\noindent (3) \textbf{Few-step distillation fragility and native 1080p structural repair.} Direct multi-step 1080p rendering across dozens of agent-directed shots is computationally prohibitive, whereas naive post-hoc super-resolution amplifies first-pass white-box, pose, and anatomical defects. Meanwhile, standard Distribution Matching Distillation (DMD)~\citep{yin2024dmd,yin2024dmd2} and Trajectory Distribution Matching (TDM)~\citep{luo2025tdm} often soften limbs or drop foreground subjects when applied naively to heterogeneous multimodal task mixtures.

\noindent (4) \textbf{Memory and latency overhead of co-hosting an LLM and DiT.} Interactive agentic production requires rapid shot previews while keeping a 27B director LLM resident. Maintaining a separate 66.7\,GB BF16 visual-language encoder inside the DiT duplicates massive memory overhead and prevents single-laptop deployment, while full-depth 50-block transformers preclude real-time interactive previews.

\noindent (5) \textbf{Source-linked multimodal, native-HD repair, and anti-drift data construction.} Training a director LLM, a multimodal DiT, a native 1080p structural refiner, and a drift-resistant bidirectional streaming path requires strict spatiotemporal provenance across curated audiovisual clips, verified native-HD clean targets, and realistic streaming error distributions.

To resolve these five challenges within one unified system, \textbf{\omni{}} makes the following core contributions:

\begin{itemize}
    \item \textbf{Visual-generation-enhanced director LLM (Omni-Agent).} We build the 27B \textbf{Omni-Director} on top of the community open-weight ModelScope post-trained Qwen3.8-27B checkpoint~\citep{merkyor2026qwen38}—a multi-teacher SFT and RLOO distilled model already equipped with strong coding, efficient reasoning, and multi-token prediction priors—and further specialize it via rank-32 LoRA SFT and RLOO over 1,331 curated trajectories from 533 source-disjoint groups. This adaptation strengthens visual localization, storyboarding, executable code-to-video and white-box 3D authoring, and closed-loop diffusion tool calling.
    \item \textbf{Multimodal unified DiTs (Omni-Base \& Omni-Flash) and unified few-step distillation.} Trained through the same end-to-end multimodal diffusion pipeline, our 32B 50-block Omni-Base and 27B 42-block Omni-Flash base transformers natively accept every condition authored by Omni-Director—T2V, image/video references, body and hand pose, white-box 3D proxies, audio references, video editing, first-pass super-resolution, denoising, and deblurring, and bounded-history bidirectional streaming stabilized by simulated error-bank replay. Paired Reference-DINO bounding-box supervision, inverse-CFG training ($w=3$), and a T2V-anchored task mixture stabilize large-scale training, eliminate pose and white-box leakage, and mitigate the unintended texture drift and over-sharpening artifacts observed in 1.0 video editing. For few-step acceleration across \emph{both} Omni-Base and Omni-Flash, we formulate a general unified distillation recipe combining TDM and on-policy motion-region DMD supervision under a T2V-dominant schedule.
    \item \textbf{Native one-step 1080p structural refiner (Omni-Refiner).} We introduce a dedicated one-step second-pass refinement path that encodes a 756p draft, lifts its latent grid from $48\times84$ to $68\times120$ via a learned upsampler, and predicts the native $1920\times1080$ clean endpoint in a single DiT forward pass at $t=0$. Supervised by global latent losses and severe-defect bounding-box plus temporal region losses on 12,000 registered native-HD pairs, Omni-Refiner repairs white-box, pose, anatomical hand, and general visual defects, raising moving-wrist retention from 0.782 to 0.907. To support stereoscopic world interaction on XR and VR headsets, we further train a dedicated 2B stereoscopic video diffusion model that synthesizes geometrically consistent binocular right-eye views with clean disocclusion completion.
    \item \textbf{Real-time Omni-Flash and shared-encoder laptop deployment.} Aligned with LynnReal-Omni 1.0, our 27B 42-block \textbf{Omni-Flash} model is first trained through the same end-to-end multimodal diffusion pipeline as Omni-Base to produce a full 30-step Flash base, and is then optionally paired with a 3-step rank-384 distilled LoRA and a 26-block Light-VAE decoder, achieving 0.479\,s end-to-end latency for 22-frame 540p previews on one H100. We further align Omni-Director's 27B backbone directly as the DiT's shared text encoder, eliminating the standalone 66.7\,GB Qwen-VL encoder for single-laptop LLM--DiT co-deployment.
    \item \textbf{Curated 190\,TB multimodal pipeline and state-of-the-art empirical results.} We extend our source-linked curation pipeline across approximately 190\,TB of carefully selected multimodal training data alongside verified native-1080p repair pairs and a 20,955-record streaming error bank. Omni-Base ranks first across 432 WorldDraft conditions with \textbf{66.81} overall, 82.64 realization, 78.44 persistence, and 18.77 leakage, while achieving steady gains on FiVE video editing at 3.84 edit gain, OpenS2V Human reference generation at 35.04 prompt CLIP, and native 1080p restoration at +6.74\,dB average Y-PSNR; meanwhile, the coupled LLM--DiT pipeline directs a verified 12-shot, 120-second audiovisual film, \emph{The Spare Battery}, maintaining consistent cast and set continuity across cuts.
\end{itemize}

\section{Related Work}
\label{sec:related}

\subsection{Native multimodal and reference-conditioned video generation}
Modern video foundation models pair spatiotemporal latent autoencoders with scalable diffusion transformers~\citep{blattmann2023align,yang2024cogvideox,kong2024hunyuanvideo,wan2025,chen2024videocrafter2,polyak2024movie}. Controllable extensions have explored camera, world, and hand-driven conditioning~\citep{wang2024motionctrl,he2024cameractrl,zhang2024cameractrlii,mao2025yume,mao2025yume15,li2025sekai,rui2026lynnrealhand,zhang2026handivid}, video editing~\citep{ceylan2023pix2video}, and unified reference interfaces such as VACE~\citep{jiang2025vace}. More recently, LTX-2~\citep{hacohen2026ltx} and MiniMax-H3~\citep{minimax2026h3} extended latent diffusion transformers to joint audiovisual generation. Building on H3's native latent codecs and LynnReal-Omni 1.0~\citep{mao2026lynnreal}, \omni{} organizes heterogeneous visual and acoustic signals—images, semantic videos, aligned body/hand poses, white-box 3D renders, edit sources, and diarized speaker audio—into explicit packed roles with positive rotary temporal offsets, while resolving the multi-task scaling instability and proxy leakage left open by prior unified models.

\subsection{Few-step distillation and regional perceptual supervision}
Distribution Matching Distillation (DMD)~\citep{yin2024dmd}, DMD2~\citep{yin2024dmd2}, and related few-step acceleration frameworks~\citep{mao2024osv,mao2026acceleration} train fast student generators by aligning student and teacher score distributions through a trainable fake-score critic. Subsequent advances align intermediate transitions via Trajectory Distribution Matching (TDM)~\citep{luo2025tdm}, mitigate autoregressive exposure bias via Self Forcing~\citep{huang2025self} and Reward Forcing~\citep{lu2025rewardforcing}, or leverage cache-aware consistency~\citep{ge2026salt}. DuoMatching~\citep{duomatching2026} complements video distribution matching with a frame-marginal image expert. Separately, perceptual and self-supervised visual features such as LPIPS~\citep{zhang2018perceptual} and DINOv2~\citep{oquab2023dinov2} provide strong local structural cues. \omni{} integrates these threads systematically: we apply paired Reference-DINO bounding-box loss during flow pretraining, combine TDM with on-policy motion-region DMD during unified distillation, and introduce severe-defect bounding-box plus temporal region supervision for one-step native 1080p refinement.

\subsection{Agentic visual creation and long-form video continuity}
Early multimodal tool agents orchestrated image editors through text prompts~\citep{wu2023visualchatgpt}. Stronger multimodal backbones—including GPT-4o~\citep{openai2024gpt4o}, Gemini 1.5~\citep{reid2024gemini15}, Claude 4~\citep{anthropic2025claude4}, and GPT-6 Astra~\citep{openai2026gpt6astra}—enabled richer code authoring and multi-step planning~\citep{chen2026code,ye2026genclaw}. In parallel, streaming video generators~\citep{zhang2025framepack,huang2025self,mao2026packforcing,rui2026biwm} extended single-shot duration under bounded context. Unlike unbounded single-stream continuation approaches, \omni{} separates intra-scene bounded-history streaming from shot-level agentic direction: Omni-Agent is explicitly trained via SFT and RLOO to localize visual evidence, write executable white-box drafts, invoke diffusion tools, review rendered shots, and pass structured cast and prop state across cuts.

\subsection{Multimodal video benchmarks}
General video benchmarks such as VBench~\citep{huang2024vbench} and VideoPhy~\citep{bansal2024videophy} evaluate visual quality and physical commonsense, while MSAVP~\citep{mao2026lynnreal} separates semantic alignment, visual quality, temporal coherence, physical plausibility, and audio synchronization. Specialized protocols test executable-world rendering (WorldDraft~\citep{worlddraft2026}), instruction-guided video editing (FiVE~\citep{five2025,li2026editingrelease} and OpenVE~\citep{openve}), and multi-subject reference generation (OpenS2V~\citep{opens2v,opens2vrelease}). We evaluate \omni{} across all of these benchmarks alongside agentic recognition, tracking, code-to-video, and end-to-end 120-second film continuity checks.

\section{Data Processing}
\label{sec:data}

\begin{figure}[!ht]
\centering
\includegraphics[width=\linewidth]{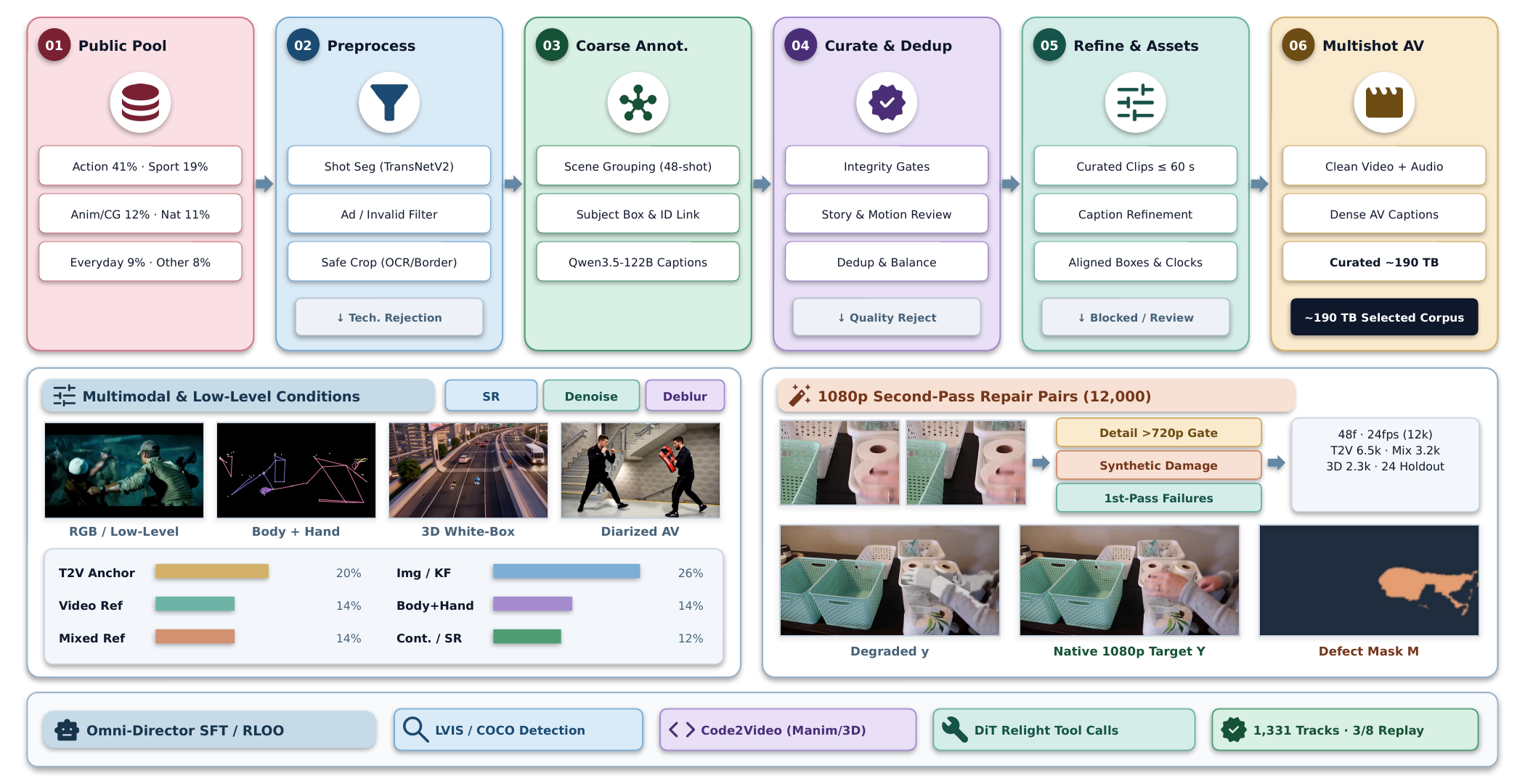}
\caption{\textbf{\omni{} multimodal data processing and native-1080p repair pair pipeline.} Top: six-stage source-linked audiovisual curation pipeline selecting approximately 190\,TB of high-quality multimodal training data. Bottom left: 2.0 aligned control streams (body/hand pose, white-box 3D proxies, diarized audio) and Omni-Agent SFT/RLOO trajectories. Bottom right: construction of 12,000 registered 48-frame native-1080p repair pairs $(y,Y,p,M)$ gated by edge/texture detail above 720p.}
\label{fig:data}
\end{figure}

Training a unified multimodal renderer, a visual-generation director, and a native 1080p structural refiner requires every training sample—whether a text-to-video clip, a body/hand pose sequence, an audio-referenced shot, an agent tool trajectory, or a degraded-to-clean 1080p pair—to retain exact provenance back to its source video, crop geometry, frame clock, and persistent subject identities. We build on the source-linked curation backbone of LynnReal-Omni 1.0~\citep{mao2026lynnreal} and substantially expand it for \omni{} with aligned body/hand pose streams, white-box 3D control pairs, diarized multi-speaker audio references, visual-agent SFT/RLOO trajectories, and a 12,000-pair native-1080p refinement bank (Figure~\ref{fig:data}).

\subsection{Source-linked audiovisual curation}
\paragraph{Shot segmentation and conservative video cleaning.}
Our raw public video pool spans live action, sports, animation, computer graphics, nature, machines, and vehicles. We propose shot boundaries using TransNetV2~\citep{soucek2020transnetv2} with a recall-oriented threshold of 0.1, then verify every candidate cut using neighboring-frame color histograms, luminance, white-pixel fraction, and edge-change statistics to distinguish true edits from camera flashes, fast pans, or brief occlusions. Continuous-action footage is segmented into windows of at most 60\,s while preserving native audio and frame clocks. Text regions are detected via PP-OCR~\citep{du2020ppocr}: static edge text persistent across shots is flagged as a watermark candidate, whereas intra-shot changing text is treated as a subtitle region. Letterbox borders are estimated across the clip so dark cinematic shots remain intact, and any cleaning crop is accepted only if it preserves at least 75\% of the original frame area.

\paragraph{Scene grouping and cross-cut subject linking.}
To construct coherent multi-shot units, we feed Qwen3.5-122B-A10B~\citep{qwen2026qwen35} contact mosaics of 48 consecutive shots with a 12-shot overlap between adjacent windows. A first pass groups shots by location and event continuity, followed by a local refinement pass over up to eight numbered frames to resolve ambiguous transitions and montage inserts. A dedicated subject locator selects a representative frame with a coarse bounding box and refines it at higher precision; a cross-cut linking pass then compares crops, keyframes, and surrounding context to track up to six reusable subject identities per clip using stable visual cues such as garments, vehicles, and materials.

\paragraph{Quality gates, deduplication, and dense annotation.}
Candidates must exhibit legible events, identifiable subjects, and sufficient usable motion, with explicit acceptance, rejection, and review states. Multi-key deduplication operates over source IDs, media hashes, temporal overlaps, and captions so multiple windows from one source contribute strictly non-overlapping evidence. After multi-stage screening, deduplication, and automated schema validation, the final curated and selected multimodal training corpus totals approximately \textbf{190\,TB}. Each retained clip carries a global summary, ordered shot captions, linked subject IDs, diarized speaker timing, sound events, and music tags. Automated checks verify strictly increasing shot clocks, in-canvas boxes, valid event intervals, and exact source resolution before admission.

\subsection{Typed 2.0 multimodal conditions and agent trajectories}
\paragraph{Appearance references and background plates.}
Appearance assets include unobstructed character portraits, object views, background plates, and ordered multi-image reference sets. When foreground objects partially occlude a subject, nearby frames are inspected to select clean crops. Clean background plates are constructed by taking the union of foreground boxes and masks, inpainting with Big-LaMA~\citep{suvorov2022lama}, and filtering out plates with residual foreground ghosts or broken geometry. Non-aligned semantic videos separately provide style or demonstrated-action cues.

\paragraph{Aligned body and hand pose.}
For articulated human control, we detect subjects with ViTDet and Detectron2~\citep{li2022vitdet,wu2019detectron2} and associate tracks temporally via bounding-box overlap, displacement, and scale. Multi-person body and hand trajectories preserve consistent person IDs and relative depth during close interactions. A shared crop transform projects both keypoints and target RGB pixels onto the identical training canvas. On clean synthetic routes, target RGB is rendered first and pose is extracted directly on the delivered frames so skeleton visualization stays strictly confined to the control stream.

\paragraph{White-box 3D proxies and mixed references.}
Executable 3D scenes and playable game prototypes record the gray proxy render, camera transform, and simulation clock together, aligned frame-for-frame to the clean target with explicit tracking of terminal padding. Mixed-reference samples combine an aligned pose or white-box stream with multiple identity portraits and background plates, filtered for timing mismatches, unrelated motion windows, or identity swaps.

\paragraph{Diarized audio references and target timing.}
Speech timing and ambient soundscapes are annotated separately using MOSS-Transcribe-Diarize~\citep{yu2026mosstranscribe} and Qwen3-Omni-Thinking~\citep{xu2025qwen3omni}, decoupling audible target speech synchronization from speaker-timbre reference audio. Multi-speaker audio-reference pairs bind character portraits and reference voice clips to synchronized audiovisual targets, with explicit schema markers distinguishing confirmed silence from missing annotations.

\paragraph{Editing pairs and Omni-Agent trajectories.}
Image/video editing and native low-level restoration records share a unified aligned source-to-target schema: editing pairs link a source clip, an instruction, and a target, optionally accompanied by edit masks, while low-level restoration pairs synthesize degraded inputs—including downsampling, sensor noise, motion/defocus blur, and compression artifacts—paired with clean targets so Omni-Base performs super-resolution, denoising, and deblurring natively in a single pass without requiring second-pass refinement. For Omni-Agent training, we curate 1,331 deduplicated multimodal trajectories across 533 source-disjoint groups spanning LVIS/COCO detection and counting, Perception Test temporal QA, DiT-assisted low-light relighting and crop verification, executable Code-to-Video authoring across Manim, PRISM, and Blender, public-archive research, and multi-shot continuity/retake review. To prevent catastrophic forgetting of general reasoning, 1,824 of the 4,864 SFT training slots—a 3/8 per-step ratio—replay base math, coding, and general multimodal trajectories, with strict source-group isolation between train and holdout splits.

\subsection{Omni-Base inventory and task scheduling}
Across our carefully selected $\approx$190\,TB multimodal corpus, sampling probabilities are governed by an explicit task schedule rather than raw source volume (Table~\ref{tab:inherited-mixture}): for example, articulated body and hand pose receive 8.0\% and 6.0\% of scheduled draws, respectively, ensuring strong fine-grained motion supervision while keeping T2V at 20.0\% alongside balanced semantic video references (14.0\%) and mixed references (14.0\%). In our controlled four-task curriculum and unified distillation sweeps in Section~\ref{sec:training-ablation}, we explicitly elevate the T2V anchor lane up to 60\% to stabilize text-driven motion generation.

\begin{table}[!htbp]
\centering\small
\caption{Omni-Base multimodal task schedule across our carefully curated and selected $\approx$190\,TB training corpus.}
\label{tab:inherited-mixture}
\begin{tabularx}{\linewidth}{@{}Xr@{}}
\toprule Training input lane & Scheduled draw probability \\
\midrule
Text-to-video (T2V) & 20.0\% \\
First-frame / keyframe generation & 12.0\% \\
Video continuation & 12.0\% \\
Ordered image references & 14.0\% \\
Semantic video references & 14.0\% \\
Aligned body pose & 8.0\% \\
Aligned hand pose & 6.0\% \\
Mixed reference inputs & 14.0\% \\
\midrule
Total & 100.0\% \\
\bottomrule
\end{tabularx}
\end{table}

\subsection{Native-1080p second-pass repair pair construction}
\label{sec:repair-data}
A central challenge in training a native 1080p second-pass refiner (\textbf{Omni-Refiner}) is preventing nominally 1080p web videos that are actually upscaled 720p streams from diluting high-frequency supervision. We construct a registered bank of $(y, Y, p, M)$ tuples over 48-frame, 2-second windows at 24\,fps, where $y$ is a degraded observation, $Y$ is a verified native $1920\times1080$ clean target, $p$ is a fixed instruction, and $M$ is a spatiotemporal defect support mask.

\paragraph{Native-HD qualification.}
Every candidate 1080p crop $Y$ is benchmarked against a downsample-to-720p-and-upsample control using edge strength, textured area, and a detail-above-720p residual score. Candidates failing to exhibit genuine sub-720p high-frequency detail are discarded; the retained UltraVideo~\citep{xue2025ultravideo} subset achieves a median detail-above-720p score of 2.48 on training windows and 3.25 on the 24-window source-disjoint holdout.

\paragraph{Dual degradation synthesis and alignment.}
To cover both fine texture loss and severe structural failures from first-pass rendering, we populate $y$ via two complementary routes: (i) \emph{controlled synthetic degradations} injecting blur, spatial softness, temporal detail loss, localized anatomical distortions, duplicated limbs, and residual gray white-box geometry onto known masked regions of $Y$; and (ii) \emph{aligned first-pass model failures} whose camera motion and unaffected background remain strictly registered to $Y$ (any draft that drifts in camera path or subject trajectory is rejected as a paired target). Defect masks $M$ localize the corrupted frames and spatial regions, while fixed captions are pre-encoded and cached alongside canvas-keyed latents.

\begin{table}[!ht]
\centering\small
\caption{Native-1080p second-pass repair pair bank (48-frame, 24\,fps windows). Holdout pairs are strictly source-disjoint.}
\label{tab:repair-bank}
\begin{tabularx}{\linewidth}{@{}Xrr@{}}
\toprule Training family & Training pairs & Held-out pairs \\
\midrule
Text-to-video (existing sources) & 4,489 & 0 \\
Mixed references & 3,181 & 0 \\
White-model control & 2,330 & 0 \\
UltraVideo~\citep{xue2025ultravideo} & 2,000 & 24 \\
\midrule
Total & 12,000 & 24 \\
\bottomrule
\end{tabularx}
\end{table}

Our initial refinement run trained on 10,608 degradation variants over 10,000 clean windows scheduled in an approximate 50:30:20 ratio across white-model, mixed-reference, and text-only repair. Expanding the corpus with 2,000 source-distinct UltraVideo~\citep{xue2025ultravideo} windows yields the 12,000-pair bank summarized in Table~\ref{tab:repair-bank}.

\subsection{Simulated error bank for bidirectional streaming stability}
\label{sec:error-bank}
In bidirectional streaming video generation, feeding the model's own previously generated frames back as history causes subtle VAE reconstruction losses, color shifts, and high-frequency softening to compound across chunks. Instead of training the denoiser solely on clean ground-truth history, we construct a verified \textbf{20,955-record error bank} spanning three complementary degradation families at $960\times544$ and 24\,fps, summarized in Table~\ref{tab:error-bank}:

\begin{itemize}
    \item \textbf{Latent round-trip degradation (20,580 records; 22, 39, 56, or 73 frames).} Source clips are encoded with the video VAE and cycled through 2--5 truncated reverse-Euler and forward-Euler round-trips on the standard DiT (4 steps each way, totaling 16--40 forwards, with peak noise $\sigma \in \{0.20, 0.28, 0.36, 0.44, 0.52\}$). Re-encoding the cycled video and subtracting the clean latent yields realistic DiT-plus-VAE round-trip residuals (median normalized RMS 0.226) that preserve the original motion timeline while capturing texture, detail, and color degradation.
    \item \textbf{Long-horizon drift simulation (210 records; 22 frames).} Starting from a 22-frame static initialization, we run locked-camera streaming rollouts (5-frame overlap plus 17 new frames per chunk with latent history feedback), subtract chunk 1 from chunks 7--10, apply a bounded $\tanh$ projection (scale 0.40--0.60, RGB clamp base 32) onto the clean sequence, and encode the resulting long-horizon drift residual (median normalized RMS 0.455).
    \item \textbf{Post-repair residual simulation (165 records; 22 frames).} Paired one-to-one with source trajectories from the drift set, an image teacher (Qwen-Image-2.1, 40 steps) repairs five anchor frames (0, 5, 11, 16, 21) using early clean frames for appearance and late frames for pose/layout, with linear inter-frame interpolation of cropped RGB corrections. Bounding the residual between repaired and clean frames (scale 0.45, base 32) and encoding to latent space captures subtle post-repair drift (median normalized RMS 0.407).
\end{itemize}

\begin{table}[!htbp]
\centering\small
\caption{Bidirectional streaming error bank (20,955 records at $960\times544$, 24\,fps). All residuals are stored in normalized VAE posterior-mode latent coordinates.}
\label{tab:error-bank}
\begin{tabularx}{\linewidth}{@{}l r r X@{}}
\toprule Error family & Records & Median RMS & Primary training role \\
\midrule
Latent round-trip & 20,580 & 0.226 & Dynamic texture/color degradation \& V2V history replay \\
Long-horizon drift & 210 & 0.455 & Long-horizon anti-drift \& cross-chunk anti-flicker \\
Post-repair residual & 165 & 0.407 & Residual drift suppression after frame-level repair \\
\midrule
Total & 20,955 & -- & Source-grouped splits \\
\bottomrule
\end{tabularx}
\end{table}

\Needspace{7\baselineskip}
\section{Method}
\label{sec:method}

To support both native 1080p film production and stereoscopic world interaction, \omni{} couples five tightly integrated components: a visual-generation-enhanced 27B director LLM named \textbf{Omni-Agent}, a unified multimodal 32B audiovisual DiT named \textbf{Omni-Base} trained with stability-preserving regional and guidance objectives, a unified few-step distillation recipe combining TDM and motion-region DMD, a native one-step 1080p second-pass refiner named \textbf{Omni-Refiner} alongside bounded-history bidirectional streaming, and a dedicated 2B stereoscopic video diffusion model for binocular XR/VR viewing. We detail each component below and present real-time Omni-Flash and shared-encoder laptop deployment in Section~\ref{sec:deployment}.

\subsection{Omni-Agent: visual-generation-enhanced director LLM}
\label{sec:agent}
Effective long-form video creation requires an agent that can perceive fine-grained visual state, author executable structural drafts, and orchestrate diffusion models as inspectable tools. We introduce the 27B \textbf{Omni-Director}, initialized from the open-weight ModelScope community post-trained Qwen3.8-27B checkpoint~\citep{merkyor2026qwen38}—which already incorporates strong code synthesis, efficient reasoning, and multi-token prediction capabilities from multi-teacher SFT and RLOO distillation—and further adapted\footnote{Base LLM weights: \url{https://www.modelscope.cn/models/Merkyor/Qwen3.8-27B-Coder390-EfficientThink-Opus5.5-GPT6Astra-Grok4.7-DSV4Pro-K3-SFT-RLOO-MTP-DFlash2}} via a rank-32 LoRA spanning 418 language and visual projection modules—totaling 220.47M trainable parameters over a frozen BF16 base—and deployed with NVFP4/FP8 mixed-quantized weights alongside BF16 LoRA adapters at inference.

\paragraph{Three synergistic capabilities.}
Our training covers three core capabilities: (i) \emph{visual understanding and localization}—identifying characters, props, support surfaces, counts, and temporal motion order so the agent can ground scene state and audit rendered frames; (ii) \emph{code-to-video scene authoring}—writing and revising executable Manim, PRISM, Blender, and low-poly 3D game programs that make camera paths, object trajectories, and physical contact explicit; and (iii) \emph{diffusion tool calling and long-form direction}—selecting native Omni-Base/Flash routes, packing typed references, inspecting returned clips, and triggering targeted retakes across multi-minute timelines.

\paragraph{SFT and leave-one-out reinforcement learning (RLOO).}
We train Omni-Agent in two stages on 8 H200 GPUs. First, supervised fine-tuning optimizes cross-entropy over assistant responses and structured tool calls with a maximum sequence length of 6,144 tokens, regularized by a frozen-base reference KL penalty of $\beta_{\mathrm{KL}}=0.30$ and a 3/8 per-step capability replay ratio to preserve general reasoning. We train with AdamW using a learning rate of $10^{-7}$ for language LoRA weights and $0.2\times$ that rate for visual LoRA weights. Second, RLOO samples 4 on-policy rollouts per prompt across 72 distinct source groups and computes leave-one-out advantages centered against the other 3 samples in each group, applying sequence-level importance correction and a KL coefficient of $0.05$ with $0.35$ replay weighting. Verifiable rewards score bounding-box/count accuracy, executable program validity and rendered motion/duration fidelity, and evidence-grounded tool inspection. Our production director checkpoint accumulates 17,584 SFT updates and 388 prior RLOO updates along the continuous adaptation chain, while subsequent mixed-continuation runs scale Code-to-Video supervision up to 5,760 deduplicated trajectories.

\paragraph{Long-form film production framework ($\ge 2$\,min).}
For multi-minute short dramas and films, our agentic short-drama production skill draws reference from the open-source ZenStory AI workflow~\citep{zenstory2026}\footnote{Short-drama production skill reference: \url{https://github.com/zenstory-ai}}, organizing multi-shot storytelling around an explicit shot plan that records cast IDs, prop states, camera framing, duration, and start/end boundary conditions. For each shot, the director either synthesizes a white-box draft or selects native keyframe/reference routes, invokes Omni-Base—or Omni-Flash for rapid preview iterations—and inspects the rendered frames against the required state transition. Approved boundary frames anchor subsequent shots, while failed shots trigger localized retakes without disturbing neighboring approved clips. Finally, video and synchronized audio streams are assembled onto a unified delivery timeline, supporting verified 2-minute audiovisual productions spanning 12 shots and 2,880 frames.

\subsection{Omni-Base: unified multimodal audiovisual DiT}
\label{sec:dit}
Aligned with LynnReal-Omni 1.0, Omni-Base is a 32B audiovisual diffusion transformer with a 66.28\,GB BF16 parameter footprint trained end-to-end for unified multimodal diffusion, comprising 50 transformer blocks with residual width 5,376, 56 attention heads of dimension 128, and feed-forward width 14,336. Video frames are compressed into 24-channel latents with $1\times2\times2$ spatial patchification, audio uses 32 latent channels, and text conditioning has dimension 5,120.

\begin{figure}[!ht]
\centering
\includegraphics[width=\linewidth]{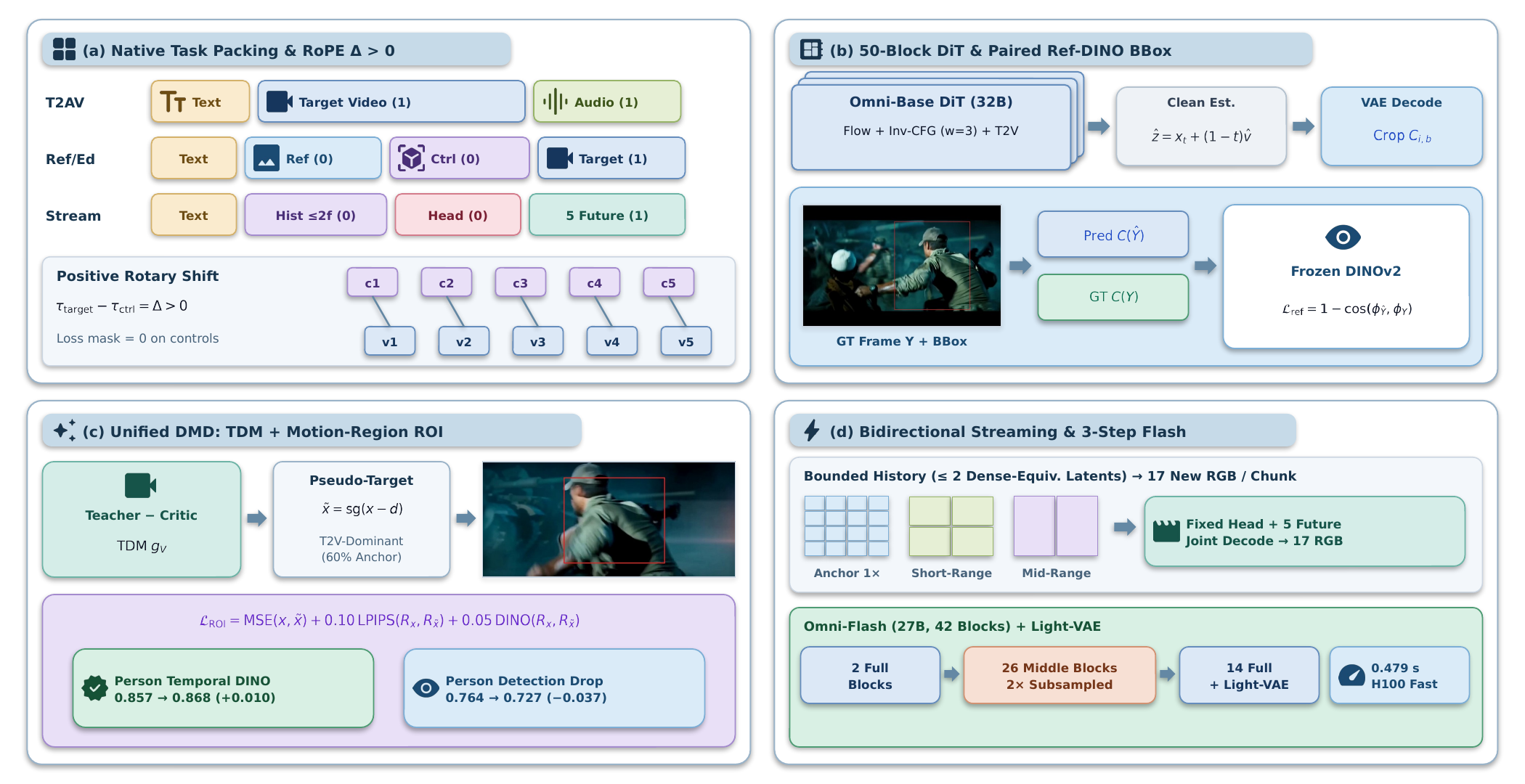}
\caption{\textbf{Unified multimodal DiT architecture, bounding-box supervision, and few-step distillation.} (a) Native multimodal task packing with binary loss masks and positive rotary offset $\Delta>0$ for aligned controls. (b) Shared 50-block DiT trained with masked flow matching, inverse-CFG ($w=3$), T2V anchor, and paired Reference-DINO bounding-box loss. (c) Unified few-step distillation combining TDM and on-policy motion-region DMD bounding-box loss under a T2V-dominant schedule. (d) Bounded-history streaming continuation and 42-block 3-step Omni-Flash acceleration.}
\label{fig:dit}
\end{figure}

We represent any multimodal request as $\mathcal{R}=(p,\mathcal{I},\mathcal{V},\mathcal{S},\mathcal{A})$, combining text prompt $p$, ordered appearance/keyframe images $\mathcal{I}$, semantic or source videos $\mathcal{V}$, frame-aligned structural and low-level controls $\mathcal{S}$—covering body and hand pose, depth, white-box 3D renders, editing sources, and degraded clips for native first-pass super-resolution, denoising, and deblurring—and audio references $\mathcal{A}$. Every packed token segment carries explicit modality and role embeddings, row indices, 3D rotary coordinates, per-row noise times, and a binary loss mask set to $0$ on conditioning or padding rows and $1$ on valid target video and audio rows, as illustrated in Figure~\ref{fig:dit}(a).

\paragraph{Eliminating control leakage via rotary offset and role isolation.}
Frame-aligned controls $\mathcal{S}$ are resampled onto the 24\,fps target clock and canvas so control and target streams share identical spatial grids. To prevent the denoiser from copying raw skeleton lines or gray white-box surfaces directly into RGB pixels, we separate aligned control rows from target rows by a constant positive displacement in rotary time:
\begin{equation}
  \tau_i^{\mathrm{target}} - \tau_i^{\mathrm{control}} = \Delta, \qquad \Delta > 0.
\end{equation}
Both rows represent the same physical timestamp, yet the positive rotary offset partitions their attention roles while the binary loss mask restricts velocity supervision strictly to clean target rows. Consequently, motion, camera geometry, and staging flow from the control stream while materials, lighting, skin, and clothing are synthesized cleanly in the target stream.

\paragraph{Native first-pass low-level restoration and texture-preserving editing.}
Beyond high-level structural controls, the same aligned conditioning interface natively supports first-pass low-level video restoration—including super-resolution, denoising, deblurring, and compression-artifact removal—without invoking the second-pass refiner. Given a clean target clip $Y$ and a composite degradation operator $\mathcal{D}_k(Y)$ spanning spatial downsampling $\downarrow_s$, sensor noise $+\sigma\epsilon$, motion or defocus blur $*k_{\mathrm{blur}}$, and codec quantization, the degraded observation $y_{\mathrm{deg}}=\mathcal{D}_k(Y)$ is packed into the aligned control stream $\mathcal{S}$ with positive rotary offset $\Delta>0$ and zero target loss mask. Because Omni-Base is trained end-to-end across both restoration and instruction-guided editing pairs under masked flow matching and regional perceptual regularization, it reconstructs crisp high-frequency detail when conditioned on degraded inputs while avoiding the over-sharpening and unintended background texture drift observed in LynnReal-Omni 1.0 video editing.

Incorporating native first-pass low-level restoration into Omni-Base pretraining also benefits Omni-Refiner in Section~\ref{sec:refine} in two ways. First, learning inverse mappings from diverse composite degradations—including downsampling, blur, sensor noise, and compression artifacts—equips the shared DiT weights with a strong spatiotemporal high-frequency prior, accelerating convergence when adapting to lifted $68\times120$ native-1080p latents. Second, because low-level restoration strictly requires preserving uncorrupted background micro-texture and exact camera/object trajectories, it regularizes the transformer against over-sharpening and structural hallucination during one-step endpoint prediction $\hat{z}=F_\theta(\ell,p,0)$.

\subsection{Stabilizing unified training and scaling}
\label{sec:flow}
Let $z^m$ denote a clean latent and $\epsilon^m \sim \mathcal{N}(0,I)$ independent Gaussian noise for target modality $m\in\{v,a\}$. Under clean-time flow matching,
\begin{equation}
  x^m_{t_m} = t_m z^m + (1 - t_m)\epsilon^m, \qquad v^{m\star} = z^m - \epsilon^m.
\end{equation}
Video noise levels follow a shifted logistic-normal distribution: for $g\sim\mathcal{N}(0,1)$ and $u=\operatorname{sigmoid}(g)$, we set $s_v = 3u/(1+2u)$ and $t_v = 1-s_v$. When valid target audio exists, its aligned clock follows $s_b = s_v/(12-11s_v)$, $s_a = 3s_b/(1+2s_b)$, and $t_a = 1-s_a$. The base flow loss averages FP32 squared velocity error over valid video rows plus $0.1\times$ the valid audio velocity MSE whenever target audio is present. To keep unified training stable across large data and compute scales without sacrificing local fidelity or text-driven motion, we introduce three coupled mechanisms:

\paragraph{Paired Reference-DINO bounding-box loss.}
Under a frame-uniform flow loss, small foreground hands or faces occupy only $k/N$ latent rows and receive vanishing gradient even when visibly malformed. On reference-conditioned pairs, we form the clean latent estimate $\hat{z}=x_{t_v}+(1-t_v)\hat{v}$, decode $\hat{Y}$, and apply a shared crop operator $C_{i,b}$ over detected moving-person and hand bounding boxes $(i,b)\in\mathcal{B}$ in both $\hat{Y}$ and the clean ground-truth video $Y$:
\begin{align}
  \mathcal{L}_{\mathrm{ref}} &= \E_{(i,b)\in\mathcal{B}}
    \bigl[1 - \cos(\phi(C_{i,b}\hat{Y}),\, \phi(C_{i,b}Y))\bigr], \\
  \mathcal{L}_{\mathrm{pre}} &= \mathcal{L}_{\mathrm{flow}} + 0.05\,\mathcal{L}_{\mathrm{ref}},
  \label{eq:ref-dino}
\end{align}
where $\phi$ is a frozen DINOv2 encoder~\citep{oquab2023dinov2}, as shown in Figure~\ref{fig:dit}(b). Concentrating perceptual supervision inside registered person/hand boxes sharpens fine anatomy and identity binding while leaving global layout and camera motion to $\mathcal{L}_{\mathrm{flow}}$.

\paragraph{Inverse-CFG distillation during training.}
To eliminate the $2\times$ inference cost of standard classifier-free guidance while preserving prompt adherence and motion amplitude, we evaluate both the conditional velocity $v_c$ and a detached captionless velocity $v_{\emptyset}$ under identical visual controls and noise levels, and regress the inverse-guided prediction
\begin{equation}
  \tilde{v} = \frac{v_c + (w - 1)\operatorname{sg}(v_{\emptyset})}{w}, \qquad w \in \{1, 3\},
  \label{eq:inverse-cfg}
\end{equation}
against $v^\star$. At optimality, $v_c \approx v_{\emptyset} + w(v^\star - v_{\emptyset})$, enabling single-pass conditional inference at $\mathrm{CFG}=1$ with strong motion dynamics and prompt fidelity.

\paragraph{T2V-anchored task mixture allocation.}
When frame-aligned controls occupy too large a share of training batches, the denoiser learns to copy supplied motion trajectories and loses its ability to synthesize coherent onset, amplitude, and ordering from text alone. Appropriately elevating the T2V sampling probability acts as a generative anchor across the shared transformer weights, directly stabilizing unified multimodal training and preventing conditional lanes from destabilizing optimization or collapsing text-driven motion synthesis. In our controlled 180-step mixture sweeps at training CFG $w=3$ detailed in Section~\ref{sec:training-ablation}, increasing the T2V share from 25\% to 60\% consistently reduces both motion-energy error and matched-pose error across seeds while maintaining stable optimization across all training runs.

\subsection{Unified few-step distillation: TDM and Motion-Region DMD}
\label{sec:distill}
Our unified few-step distillation recipe applies directly to \emph{both} Omni-Base—for example, our 8-step restoration and few-step LoRA adapters—and Omni-Flash for 3-step real-time generation. Distilling a unified multimodal DiT down to 3--8 denoising steps is substantially harder than T2V-only distillation because each student transition spans a wide noise interval where foreground limbs or conditioned identities easily blur or vanish. We stabilize unified few-step distillation by combining two complementary objectives under a \textbf{T2V-dominant distillation schedule}, ensuring the student continuously maintains text-to-motion priors alongside conditional lanes, as shown in Figure~\ref{fig:dit}(c):

\begin{enumerate}
    \item \textbf{Trajectory Distribution Matching (TDM).} Following~\citep{luo2025tdm}, we partition the trajectory into non-overlapping transition intervals, differentiate through one selected student transition per update, and align the student against a frozen full-depth teacher and trainable fake-score critic using a normalized pseudo-Huber surrogate.
    \item \textbf{On-policy motion-region DMD bounding-box loss.} Because on-policy student rollouts lack paired ground-truth RGB frames, we form the detached DMD pseudo-target $\tilde{x}=\operatorname{sg}(x-d)$, where $d$ is the TDM teacher--critic update direction, detect active motion, person, and hand boxes on the generated clip, and apply shared decoded crops $R(\cdot)$ through frozen LPIPS and DINOv2 encoders:
    \begin{align}
      \mathcal{L}_{\mathrm{ROI}} ={}& \mse(x, \tilde{x})
        + 0.10\,\operatorname{LPIPS}\bigl(R(D(x)),\, R(D(\tilde{x}))\bigr) \nonumber \\
        &+ 0.05\,\Bigl[1 - \cos\bigl(\phi(R(D(x))),\, \phi(R(D(\tilde{x})))\bigr)\Bigr].
      \label{eq:roi-dmd}
    \end{align}
\end{enumerate}

\subsection{Omni-Refiner: native one-step 1080p second-pass refinement}
\label{sec:refine}
\begin{figure}[!ht]
\centering
\includegraphics[width=\linewidth]{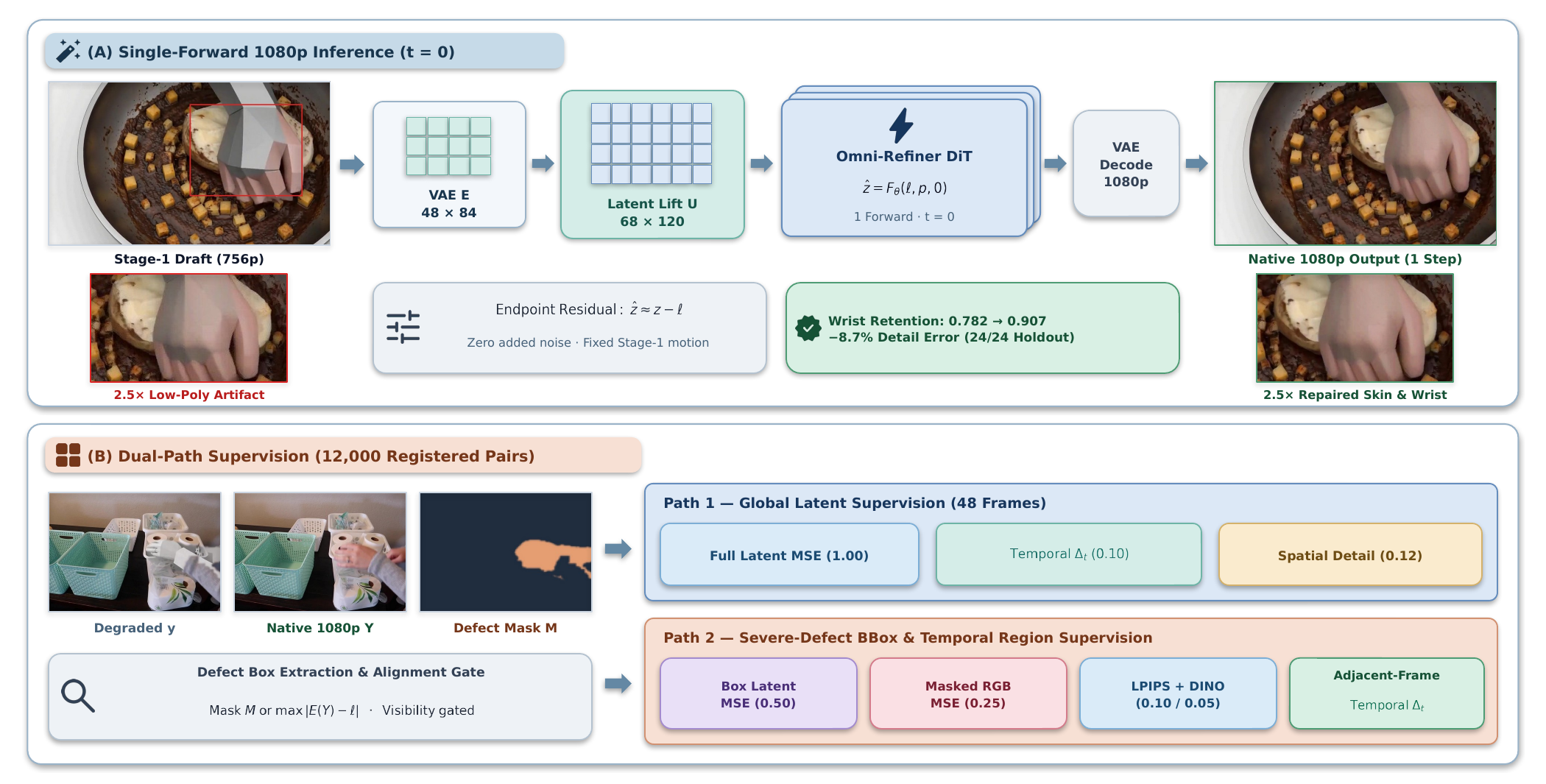}
\caption{\textbf{Omni-Refiner: native one-step 1080p second-pass refinement.} (A) Inference lifts a 30-step 756p draft through a frozen VAE and a learned latent upsampler to the native 1080p latent grid, then predicts the clean 1080p endpoint in a single DiT forward pass at $t=0$, repairing faceted low-poly hand, pose, and structural artifacts. (B) Dual-path training on 12,000 registered 48-frame pairs combines global full-latent supervision with gated severe-defect bounding-box and adjacent-frame temporal region losses.}
\label{fig:refine}
\end{figure}

Even well-converged 756p first-pass renders can retain subtle geometric or visual flaws—such as residual white-box proxy seams, slightly distorted body poses, softened hands, or fine-texture blur—when synthesizing complex multi-object interactions. Running a full multi-step 1080p diffusion pass from Gaussian noise would multiply inference latency across multi-shot films, whereas conventional video super-resolution tends to sharpen and amplify first-pass structural mistakes rather than correct them. To resolve this trade-off, we introduce \textbf{Omni-Refiner}, a native one-step second-pass refiner that elevates a 756p draft to $1920\times1080$ in a single DiT forward pass while actively repairing white-box, pose, hand, and broader structural artifacts, as illustrated in Figure~\ref{fig:refine}.

\paragraph{Single-forward endpoint formulation.}
Instead of re-noising the Stage-1 output for multi-step sampling, Omni-Refiner operates directly in the native 1080p latent space. Given a 30-step Stage-1 draft $y_{756}$ at $1344\times756$, we pad the frame to $1344\times768$, encode its posterior mode through the frozen VAE encoder $E$ into a $48\times84$ latent grid, and lift the representation via a lightweight learned latent upsampler $U$ to the native 1080p latent resolution of $68\times120$. In parallel, each ground-truth native $1920\times1080$ clip $Y_{1080}$ is padded to $1920\times1088$ and encoded as $z=E(Y_{1080})$. During inference and training, Omni-Refiner places the lifted draft $\ell=U(E(y_{756}))$ directly onto the target video tokens together with the shot prompt $p$ and zero injected Gaussian noise, predicting the clean native 1080p endpoint in a single forward evaluation at $t=0$:
\begin{equation}
  \ell = U(E(y_{756})), \qquad z = E(Y_{1080}), \qquad \hat{z} = F_\theta(\ell, p, 0).
\end{equation}
Viewed over the unit noise schedule $[1,0]$, direct clean-endpoint prediction is algebraically equivalent to estimating the structural correction residual $z-\ell$. Because the lifted draft already carries the shot's camera trajectory, lighting mood, and global scene layout, the network preserves Stage-1 motion fidelity verbatim while devoting its full capacity to synthesizing native 1080p micro-texture and correcting malformed hands, pose distortions, white-box seams, and residual visual artifacts.

\paragraph{Dual-path global and local-defect supervision.}
Because severe artifacts such as faceted wrists, broken fingers, or localized pose errors occupy only a tiny fraction of a 1080p frame, optimizing a uniform full-frame reconstruction objective allows the refiner to leave local defects unrepaired while still lowering average error. We therefore adapt the transformer's attention and feed-forward projections over 12,000 registered 48-frame native-HD pairs from Table~\ref{tab:repair-bank} using a complementary dual-path objective. The global path enforces full-frame spatiotemporal consistency across the entire native latent grid by combining latent reconstruction error, adjacent-frame temporal difference regularization, and a spatial-detail residual term that rewards crisp high-frequency recovery. The local-defect path specifically focuses optimization on the hardest failure regions: for each training clip, we localize the severe-defect bounding box from the registered failure mask $M$—or, when no explicit mask is present, from the peak aligned residual $|z-\ell|$—and apply visibility and alignment gates before computing focused supervision. Within this gated region, the model jointly minimizes box-level latent error alongside decoded local-crop perceptual losses—combining masked RGB reconstruction, spatial LPIPS, and patch-level DINO similarity—paired with an adjacent-frame temporal region difference term over the mask intersection to eliminate frame-to-frame flicker on moving hands and limbs.

\subsection{Bounded-history bidirectional streaming inference and anti-drift replay}
\label{sec:streaming}
The unified model natively supports continuous \textbf{bidirectional streaming inference} over multi-minute single-scene sequences through a three-tier bounded-history interface, as shown in Figure~\ref{fig:dit}(d). At every streaming chunk, the last delivered RGB frame is independently re-encoded into the fixed target head at slot 0, followed by five predicted future latents; joint decoding of all six target latents and removal of the repeated boundary frame yields 17 new RGB frames per 4-forward chunk. To bound attention complexity and prevent unbounded KV/latent growth across arbitrary durations, the retained history context is organized into three tiers:
\begin{itemize}
    \item \textbf{Initial anchor frame (full resolution):} retains the opening scene latent at full spatial resolution to lock global subject identity, attire, and lighting over long horizons.
    \item \textbf{Medium-range history (up to 8 frames, $4\times$ spatially downsampled):} preserves coarse chronological layout across intermediate history at $1/16$ token cost per latent frame.
    \item \textbf{Short-range context (2 frames, $2\times$ spatially downsampled):} maintains high-continuity local motion dynamics immediately preceding the fixed boundary head at $1/4$ token cost per latent frame.
\end{itemize}
Together, these three history tiers cap total memory overhead at $1 + 8/16 + 2/4 = 2$ dense-equivalent latent frames regardless of sequence length.

\paragraph{Simulated error-bank history replay during training.}
To directly suppress streaming error accumulation without distorting clean target supervision, we inject signed latent residuals from the simulated error bank in Section~\ref{sec:error-bank} into the bidirectional streaming training loop. On each triggered step, sampled with replay probability $0.05$--$0.20$, one error family and record are sampled uniformly, resampled in normalized latent coordinates, randomly scaled in $[0.25, 1.0]$, and clipped to a relative history RMS cap of $0.10$. The simulated error is added \emph{only} to the spatially downsampled \textbf{medium- and short-range history tokens}, leaving the full-resolution anchor frame, fixed boundary head, clean future velocity target, and text conditioning completely clean, while sharing the identical perturbation across CFG branches within the step. Training under this simulated history noise teaches the denoiser to actively recover clean appearance and suppress cross-chunk flicker during 2-minute continuous rollouts.

\subsection{Immersive stereoscopic video generation for XR and VR}
\label{sec:stereo}
Standard monocular video lacks binocular disparity and appears flat when viewed inside head-mounted XR and VR displays or spatial computing environments. Extending \omni{} from conventional 2D film production to interactive stereoscopic worlds in XR and VR requires synthesizing a geometrically consistent right-eye counterpart for every generated shot—preserving exact scene lighting, fine textures, and temporal coherence while hallucinating plausible background content inside newly revealed disocclusion regions behind foreground objects.

\paragraph{Binocular conditioning with a 2B stereoscopic video diffusion model.}
We train a dedicated \textbf{2B stereoscopic video diffusion model} that operates as a modular binocular synthesis stage on top of monocular clips rendered by Omni-Base, Omni-Refiner, or Omni-Flash. Given a monocular left-eye video clip, a geometry-projected partial right-eye view, and a binary visibility mask indicating disoccluded pixels, the model encodes the left-eye stream, the masked right-eye observation, and the spatiotemporal disocclusion mask into aligned latent conditioning channels concatenated with the noisy right-eye target latents. The newly introduced conditioning projection columns are zero-initialized so optimization begins smoothly from the pretrained video diffusion prior without perturbing its spatiotemporal dynamics.

\paragraph{Disocclusion-weighted flow matching and comfortable XR/VR viewing.}
Because binocular view synthesis fails most visibly along thin foreground occlusion boundaries—where inconsistent hallucination induces binocular rivalry, double edges, or visual fatigue inside XR and VR headsets—training follows rectified flow matching with elevated loss weighting $w_j = 1 + \lambda\,h_j$ over disoccluded tokens, where $h_j \in [0,1]$ denotes the local disocclusion fraction. Focusing optimization on newly revealed regions encourages crisp, parallax-consistent texture completion behind foreground silhouettes while maintaining tight photometric and color fidelity across visible surfaces. At inference, visible projected right-eye pixels are composited with the synthesized disoccluded regions, producing temporally stable side-by-side stereoscopic 3D video ready for direct playback on XR/VR headsets and stereoscopic displays. Because this stage consumes any rendered monocular clip without altering upstream direction, multi-shot films authored by Omni-Director can be elevated directly into immersive 3D experiences.

\section{Efficient Deployment: Flash and Shared-Encoder Laptop Paths}
\label{sec:deployment}

Agentic video production invokes the renderer repeatedly during draft exploration, shot review, and retakes. To make \omni{} practical across workstation GPUs and single unified-memory laptops, we combine architectural acceleration via \textbf{Omni-Flash} and \textbf{Light-VAE} with shared text-encoder alignment.

\subsection{Omni-Flash: 30-step base and 3-step real-time distilled LoRA}
\label{sec:flash}
Omni-Flash reduces denoiser depth from 50 to 42 blocks with 27B parameters while retaining full multimodal compatibility. The first 2 and last 14 blocks attend over the full spatiotemporal token grid; in the 26 middle blocks, video tokens are spatially subsampled by $2\times$ along both axes while preserving boundary rows, boundary columns, and original 3D rotary coordinates, whereas text and audio tokens remain dense. Denoting spatial token selection by $P$, middle-stack execution by $F_{\mathrm{mid}}$, and nearest-neighbor scatter-back by $U$, the residual update is
\begin{equation}
  H_{\mathrm{out}} = H + U\bigl(F_{\mathrm{mid}}(PH) - PH\bigr),
\end{equation}
compressing middle-stack sequence length from $N_v+N_t+N_a$ to roughly $N_v/4+N_t+N_a$ while preserving full temporal resolution.

Aligned with LynnReal-Omni 1.0, Omni-Flash is built in two stages rather than through DMD distillation alone. First, a \textbf{30-step Flash Base} undergoes the same end-to-end multimodal diffusion pipeline as Omni-Base, combining masked flow matching, paired Reference-DINO bounding-box supervision, inverse-CFG, and a T2V-anchored task mixture across the full multimodal corpus. Second, an optional rank-384 \textbf{3-step distilled LoRA} is trained with our unified few-step distillation recipe from Section~\ref{sec:distill} against a full-depth teacher and fake-score critic on 120-frame clips at 24\,fps, enabling 360-frame $1344\times768$ rendering in just three forward passes. In matched 30-step H200 benchmarks, sequence packing cuts denoising time by 16.5\%, from 558.42\,s down to 466.34\,s, with peak allocated memory at 93.21\,GiB and identical output latent hashes.

\subsection{Lightweight VAE decoder and real-time H100 latency}
With 3--4 denoising steps, the 36-block spatiotemporal VAE decoder becomes the dominant inference bottleneck. We distill it into a 26-block \textbf{Light-VAE} student retaining the frozen encoder and 24-channel latent contract, trained on a 60\% source and 40\% generated latent mixture with $\sigma=0.03$ Gaussian perturbations using $L_1 + 5L_2^2$ reconstruction, multiscale spatial pyramid, gradient, wavelet, and SSIM terms, temporal difference and acceleration losses, frozen DINOv2 feature matching, and an encoder-cycle penalty after step 800, with full loss weights listed in Appendix~\ref{app:runtime}.

Combining projection fusion, W8A8/autotuned INT8 GEMM, FlashAttention-3, cached time modulation, GPU RGB conversion, and Light-VAE on one H100 for 22-frame 540p clips at 24\,fps, peak memory drops from 77.2 to 53.9\,GiB for 4-step Standard at 0.959\,s total and to \textbf{46.4\,GiB} for 3-step \textbf{Omni-Flash}, achieving \textbf{0.479\,s} full generation-plus-decoding latency—and 0.377\,s on the narrower denoiser-plus-decoder path~\citep{mao2026lynnreal}—surpassing real-time playback by $1.9\times$.

\subsection{Aligning Omni-Director as the shared DiT text encoder}
\label{sec:laptop}
In the long-form production loop, our 27B \textbf{Omni-Director} alternates between shot planning, inspection, and invoking the DiT. Keeping the DiT's original standalone Qwen-VL conditioner resident alongside Omni-Director duplicates 66.7\,GB of BF16 weights, or roughly 16.7\,GB at INT4, preventing the full agentic stack from fitting comfortably on a single laptop.

To eliminate this redundancy, we align Omni-Director directly to serve as the DiT's shared text encoder via a lightweight conditioning adapter trained to map Omni-Director's hidden text representations into the DiT conditioning space while preserving role-specific prompt semantics. Replacing the standalone 66.7\,GB conditioner reduces total INT4 weight floors to roughly 13.5\,GB for Omni-Director plus 16.6\,GB for Omni-Base, or 13.5\,GB for Omni-Flash, leaving ample headroom for activations and codecs on a 64--96\,GB unified-memory laptop, consistent with local H3 execution on 64\,GiB Apple Silicon~\citep{shi2026localh3}.

\section{Experiments}
\label{sec:experiments}

We evaluate \omni{} across four dimensions: executable-world rendering on WorldDraft, video editing on FiVE and OpenVE, and subject-referenced generation on OpenS2V; Omni-Agent visual understanding, tool-assisted tracking, and code-to-video benchmarks; controlled ablations of our regional bounding-box, inverse-CFG, and T2V-mixture objectives; and native 1080p structural repair, streaming rollouts, 120-second film continuity, and stereoscopic 3D generation. All Omni-Base evaluations use the 32B base diffusion model, matching the standard-versus-Flash split of LynnReal-Omni 1.0 detailed in Appendix~\ref{app:identity}.

\subsection{Executable-world rendering, video editing, and reference generation}
\label{sec:render-eval}

\paragraph{WorldDraft.}
WorldDraft evaluates how accurately a renderer transforms an executable 3D/game draft into a requested visual appearance across 48 worlds and 9 conditions (432 total cases)~\citep{worlddraft2026}. As shown in Table~\ref{tab:worlddraft}, \textbf{\omni{}} achieves an overall score of \textbf{66.81}, ranking first among all 12 open-weight and commercial systems—outperforming LynnReal-Omni 1.0 (+1.92), Seedance 2.5 (+2.08), MiniMax-H3 (+3.18), and Wan 3.0 (+3.45). In particular, \omni{} leads in appearance \textbf{Realization (82.64)} and temporal \textbf{Persistence (78.44)} while slashing \textbf{Source Appearance Leakage} to \textbf{18.77} (down 11.77 points from Omni 1.0 and 22.80 points lower than Seedance 2.5), confirming that our rotary-offset role separation and regional supervision keep proxy geometry from bleeding into rendered RGB. Notably, high source preservation scores on several prior models (e.g., SolarRenderer at 63.28 or Wan2.1-VACE at 60.97) coincide with high source appearance leakage (40.37 and 64.17, respectively), indicating that those renderers copy gray proxy shading rather than synthesizing requested materials. By contrast, \omni{} decouples structural geometry from surface appearance, achieving the highest overall balance across all 432 conditions.

\begin{table}[!htbp]
\centering\small
\caption{WorldDraft results across 48 worlds $\times$ 9 conditions (432 cases). Omni 2.0 is evaluated directly on all 432 conditions; external baselines are quoted from official WorldDraft Table 1~\citep{worlddraft2026}. $^\dagger$Commercial models.}
\label{tab:worlddraft}
\begin{tabularx}{\linewidth}{@{}Xrrrrrr@{}}
\toprule Model & Preserve $\uparrow$ & Realize $\uparrow$ & Quality $\uparrow$ & Persist $\uparrow$ & Leakage $\downarrow$ & Overall $\uparrow$ \\
\midrule
\textbf{LynnReal-Omni 2.0} & 52.75 & \textbf{82.64} & 61.90 & \textbf{78.44} & \textbf{18.77} & \textbf{66.81} \\
LynnReal-Omni 1.0 & 60.52 & 75.51 & 65.48 & 68.41 & 30.54 & 64.89 \\
\midrule
Seedance 2.5$^\dagger$ & 58.66 & 75.55 & 63.10 & 69.20 & 41.57 & 64.73 \\
MiniMax-H3 & 50.70 & 76.38 & 64.06 & 70.32 & 28.64 & 63.63 \\
Wan 3.0$^\dagger$ & 44.37 & 80.40 & \textbf{66.92} & 75.41 & 27.39 & 63.36 \\
Bernini-R & 61.81 & 72.41 & 63.88 & 64.80 & 43.16 & 62.97 \\
SolarRenderer & \textbf{63.28} & 69.97 & 62.48 & 61.68 & 40.37 & 62.59 \\
Wan2.2-VACE & 60.52 & 70.25 & 64.11 & 62.09 & 33.60 & 62.43 \\
C2R & 53.05 & 71.14 & 65.14 & 64.96 & 43.03 & 61.10 \\
VINO & 52.83 & 67.95 & 63.43 & 60.38 & 38.26 & 59.78 \\
UniVideo & 53.34 & 67.31 & 63.01 & 59.10 & 52.24 & 57.82 \\
OmniWeaving & 61.61 & 66.37 & 62.02 & 58.01 & 50.97 & 57.62 \\
Wan2.1-VACE & 60.97 & 60.86 & 60.78 & 51.68 & 64.17 & 56.89 \\
\bottomrule
\end{tabularx}
\end{table}

\begin{figure}[!htbp]
\centering
\includegraphics[width=0.94\linewidth]{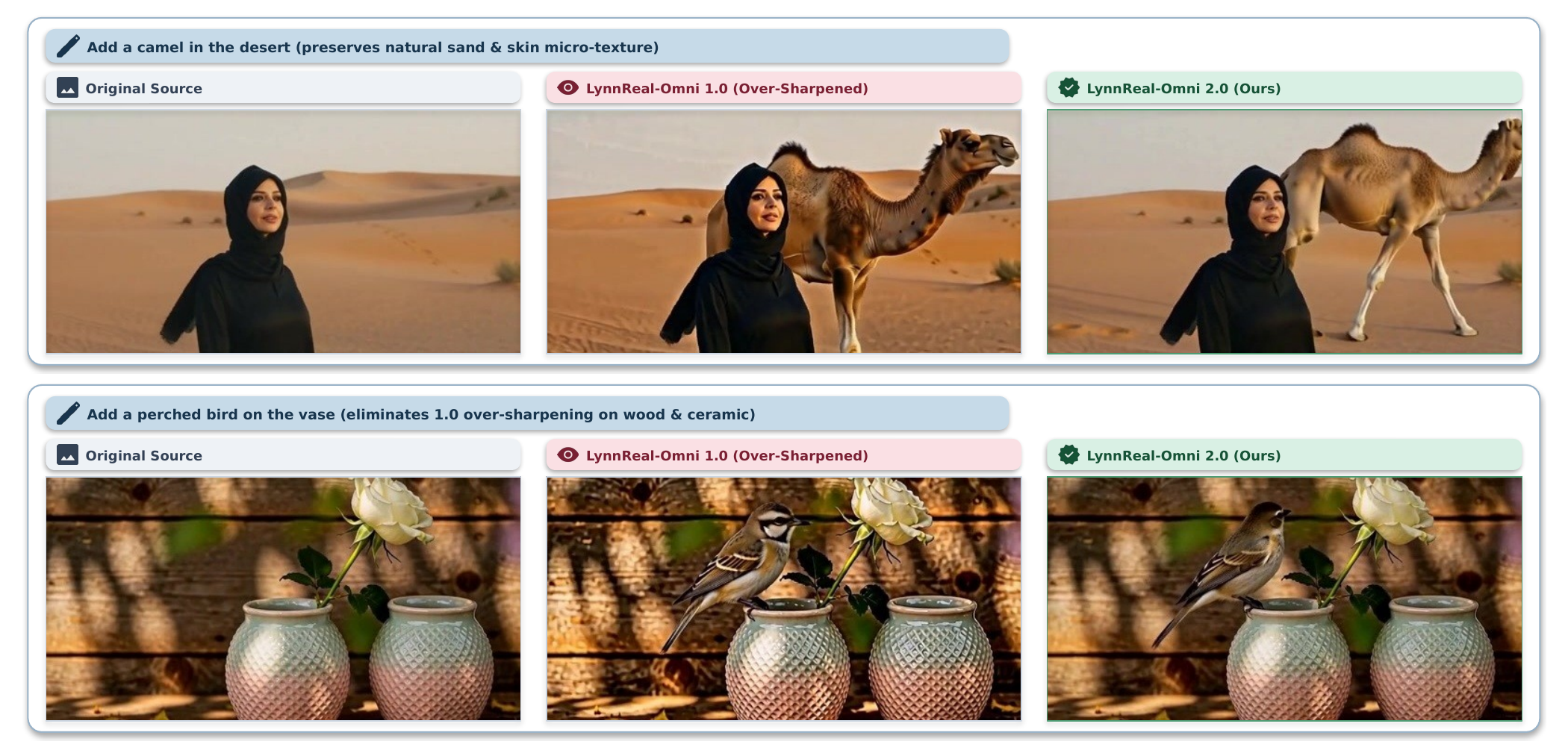}
\caption{\textbf{Video editing texture and sharpening comparison (Original vs.\ LynnReal-Omni 1.0 vs.\ \omni{}).} \omni{} inserts the requested camel (top) and perched bird (bottom) while eliminating the harsh over-sharpening and background texture drift observed in LynnReal-Omni 1.0.}
\label{fig:edit-sharpening}
\end{figure}

\begin{figure}[!htbp]
\centering
\includegraphics[width=0.94\linewidth]{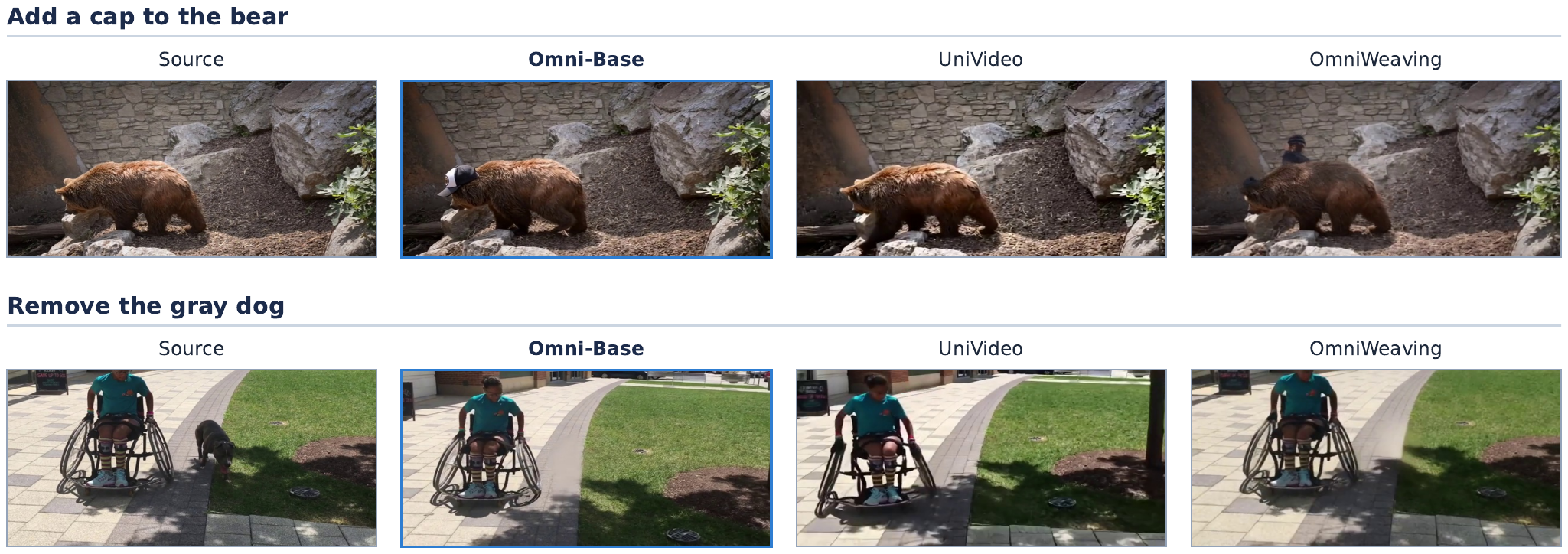}
\caption{\textbf{Matched FiVE video editing comparisons} for object addition (bear scene) and removal (girl-and-dog scene).}
\label{fig:video-editing}
\end{figure}

\paragraph{Video editing (FiVE, OpenVE) and reference generation (OpenS2V).}
We evaluate matched video editing on 72 FiVE source--instruction pairs~\citep{five2025,li2026editingrelease} and subject-referenced generation on 60 OpenS2V prompt--reference sets—20 each from the Human, Open, and Single splits~\citep{opens2v,opens2vrelease}—sampling four evenly spaced frames per clip for CLIP~\citep{radford2021clip} and DINO scoring. As shown in Table~\ref{tab:edit-reference-primary}(a), \omni{} leads matched FiVE editing with \textbf{3.84} CLIP edit gain—surpassing MiniMax-H3 Base by 0.39, LynnReal-Omni 1.0 by 0.11, UniVideo by 0.95, and OmniWeaving by 0.71, while peaking at 8.19 on edit split 2 and 5.63 on split 5—alongside \textbf{31/72} target-positive margins. On OpenS2V reference generation, \omni{} improves overall prompt alignment to \textbf{33.41} over LynnReal-Omni 1.0 at 33.06, Phantom 1.3B at 32.99, and SkyReels-A2 at 31.12, and leads all compared models including MiniMax-H3 Base on the Human split in Table~\ref{tab:edit-reference-primary}(b) at \textbf{35.04} versus 34.97 for H3 Base and 34.32 for Omni 1.0. In the structured verification checks of Table~\ref{tab:expanded-control}, 55/72 FiVE edits clearly realize the requested change with 51/72 passing bidirectional source-versus-edit order checks, and 42/60 OpenS2V clips satisfy all four criteria simultaneously, including 59/60 intra-shot identity consistency and 54/60 instruction match. On the 32-case OpenVE panel, \omni{} averages 2.57/5 overall, excelling at local object replacement at 4.58/5 while highlighting camera-trajectory editing at 1.00/5 as a targeted area for future data expansion. Relative to LynnReal-Omni 1.0, \omni{} notably mitigates unintended background texture drift and over-sharpening artifacts in video editing\footnote{Tracked in LynnReal-Omni 1.0 issue report: \url{https://github.com/LynnReal-AI/LynnReal-Omni/issues/3}}, preserving natural surface micro-texture in unedited regions (Figure~\ref{fig:edit-sharpening}). Matched FiVE qualitative comparisons appear in Figure~\ref{fig:video-editing}.

\InputIfFileExists{tables/edit_reference_protocol.tex}{}{}
\newcommand{\FiVEEditPrimaryRows}{%
UniVideo & 2.89 & 26 / 72 \\
OmniWeaving & 3.13 & 28 / 72 \\
\midrule
MiniMax-H3 Base & 3.45 & 28 / 72 \\
LynnReal-Omni 1.0 & 3.73 & \textbf{31 / 72} \\
\textbf{LynnReal-Omni 2.0} & \textbf{3.84} & \textbf{31 / 72} \\
}
\newcommand{\OpenSTVHumanRows}{%
MiniMax-H3 Base & 34.97 \\
LynnReal-Omni 1.0 & 34.32 \\
\textbf{LynnReal-Omni 2.0} & \textbf{35.04} \\
}

\begin{table}[!htbp]
\centering\small
\setlength{\tabcolsep}{4pt}
\caption{Matched instruction adherence on (a) FiVE video editing (72 pairs) and (b) OpenS2V Human-split reference generation (20 sets), reported in CLIP cosine points with complete per-task comparisons.}
\label{tab:edit-reference-primary}
\begin{minipage}[t]{0.55\linewidth}
\centering
\textbf{(a) FiVE Video Editing (72 pairs)}\\[3pt]
\begin{tabularx}{\linewidth}{@{}Xrr@{}}
\toprule
Model & Edit gain $\uparrow$ & Target-pos. $\uparrow$ \\
\midrule
\FiVEEditPrimaryRows
\bottomrule
\end{tabularx}
\end{minipage}\hfill
\begin{minipage}[t]{0.41\linewidth}
\centering
\textbf{(b) OpenS2V Human (20 sets)}\\[3pt]
\begin{tabularx}{\linewidth}{@{}Xr@{}}
\toprule
Model & Prompt CLIP $\uparrow$ \\
\midrule
\OpenSTVHumanRows
\bottomrule
\end{tabularx}
\end{minipage}
\end{table}

\begin{table}[!htbp]
\centering\small
\caption{Structured state-transfer and subject-consistency checks for Omni-Base on the FiVE and OpenS2V cohorts.}
\label{tab:expanded-control}
\begin{tabularx}{\linewidth}{@{}lXr@{}}
\toprule Benchmark & Verification check & Passing cases \\
\midrule
FiVE & Edited-state recognition & 55 / 72 \\
 & Bidirectional source \& edit recognition & 51 / 72 \\
 & Paired recognition + applicable yes/no checks & 38 / 72 \\
\midrule
OpenS2V & All referenced subjects visible & 43 / 60 \\
 & Reference appearance retained & 47 / 60 \\
 & Within-shot subject identity consistent & 59 / 60 \\
 & Instruction match & 54 / 60 \\
 & All four criteria satisfied simultaneously & 42 / 60 \\
\bottomrule
\end{tabularx}
\end{table}

\subsection{Omni-Agent: visual understanding, tool calling, and code-to-video}
\label{sec:agent-eval}
Table~\ref{tab:agentbench} summarizes the gains from our visual-generation-enhanced LLM adaptation and DiT-assisted tool loop. Relative to the unadapted Qwen3.8-27B checkpoint, Omni-Agent improves held-out MVBench motion recognition from \textbf{21/28 to 23/28}, raises GSM8K from \textbf{15/16 to 16/16}, maintains POPE object presence at 23/24, and lifts six-case grounded visual reasoning from \textbf{3/6 to 6/6} on raw frames and from 4/6 to 6/6 with H3 relighting.

When DiT-assisted visual tools are enabled at inference, the same Omni-Agent weight achieves a nearly $6\times$ jump on 20 long-window TrackingBench queries—from \textbf{3.68 to 21.44 AJ} (surpassing optical-flow assistance at 17.35 AJ)—and improves low-light LVIS exact positive counting from 9/16 to 10/16. Crop verification raises LVIS named-instance counting from 26/32 to 29/32 (dev) and 28/32 (held-out), while joint multi-subject region assignment improves DAVIS-24 accuracy from 170/232 to 174/232 with zero duplicate assignments. In Code-to-Video authoring, Omni-Agent generates valid animated motion on \textbf{5/6} authored Manim scenes and \textbf{8/10} public PRISM tasks.

\begin{table}[!htbp]
\centering\small
\caption{Omni-Agent visual-language adaptation, DiT tool-assisted inspection, and end-to-end film continuity.}
\label{tab:agentbench}
\begin{tabularx}{\linewidth}{@{}Xrr@{}}
\toprule Visual-language adaptation & Qwen3.8-27B checkpoint & Omni-Agent \\
\midrule
MVBench motion subset & 21 / 28 & \textbf{23 / 28} \\
POPE object presence & 23 / 24 & 23 / 24 \\
GSM8K math retention & 15 / 16 & \textbf{16 / 16} \\
Grounded visual reasoning (raw frames) & 3 / 6 & \textbf{6 / 6} \\
\midrule
DiT-assisted visual evidence & Direct reading & With DiT tools \\
\midrule
Low-light LVIS exact count (positive cases) & 9 / 16 & \textbf{10 / 16} \\
TrackingBench (20 long-window queries, AJ) & 3.68 & \textbf{21.44} \\
\midrule
Region verification & Direct / Indep. & Verified / Joint \\
\midrule
LVIS named instances (dev / held-out) & 26 / 32 \quad 26 / 32 & \textbf{29 / 32} \quad \textbf{28 / 32} \\
DAVIS-24 multi-subject assignment & 170 / 232 & \textbf{174 / 232} \\
\midrule
120-s film continuity (\emph{The Spare Battery}) & Confirmed & Total cuts \\
\midrule
Cast and set consistency across cuts & \textbf{11} & 11 \\
Visible battery prop state across cuts & \textbf{8} & 11 \\
\bottomrule
\end{tabularx}
\end{table}

\subsection{Training stability and distillation ablations}
\label{sec:training-ablation}
We isolate each training and distillation component on controlled 128-step (480p, 12\,fps, 8-step rollout) and 180-step (inference CFG 1) benchmarks evaluated over 100 paired held-out test cases across two seeds (Table~\ref{tab:ablate}; additional ablation metrics in App.~\ref{app:mixtures}).

\begin{table}[!htbp]
\centering\small
\caption{Controlled 128-step (upper) and 180-step (lower) ablations isolating regional bounding-box supervision, inverse-CFG distillation, and T2V mixture share.}
\label{tab:ablate}
\begin{tabularx}{\linewidth}{@{}l X r r@{}}
\toprule Ablation & Metric & Base & Variant \\
\midrule
Paired Reference-DINO & Reference DINO $\uparrow$ & 0.4545 & \textbf{0.4727} \\
 & Motion-energy error $\downarrow$ & 0.5943 & \textbf{0.5555} \\
Motion-region DMD & Person temporal DINO $\uparrow$ & 0.8574 & \textbf{0.8676} \\
 & Person-detection drop $\downarrow$ & 0.7637 & \textbf{0.7266} \\
\midrule
Inverse-CFG ($w=1 \to 3$) & First-segment CLIP $\uparrow$ & 0.2939 & \textbf{0.2989} \\
 & Motion-energy error $\downarrow$ & 0.6083 & \textbf{0.4900} \\
T2V share ($25\% \to 60\%$) & Motion-energy error $\downarrow$ & 0.5287 & \textbf{0.4900} \\
 & Matched-pose error $\downarrow$ & 0.1557 & \textbf{0.1419} \\
\bottomrule
\end{tabularx}
\end{table}

\paragraph{Regional bounding-box losses.}
Paired Reference-DINO improves appearance-reference similarity by $+0.0182$ (95\% source-cluster CI $[0.0057, 0.0354]$) while simultaneously lowering motion-energy error from 0.5943 to 0.5555. During few-step distillation, on-policy Motion-Region DMD raises person temporal DINO by $+0.0101$ (CI $[0.0014, 0.0198]$) and reduces person-detection drop by $0.0371$, confirming that localized perceptual supervision preserves foreground subjects across large denoising transitions.

\paragraph{Inverse-CFG and T2V anchor.}
Switching training inverse-CFG from $w=1$ to $w=3$ cuts motion-energy error by $0.1183$ (CI $[-0.1681, -0.0672]$) and prevents prompt-alignment drift under single-pass inference. Raising the T2V share from 25\% to 60\% improves both motion-energy error (0.5287 $\to$ 0.4900) and matched-pose error (0.1557 $\to$ 0.1419) across both seeds, supporting our T2V-anchored mixture design. All eight ablation runs converged smoothly without training instability.

\subsection{Qualitative results, white-box leakage, and 1080p repair}
\label{sec:repair-eval}
\begin{figure}[!htbp]
\centering
\includegraphics[width=\linewidth]{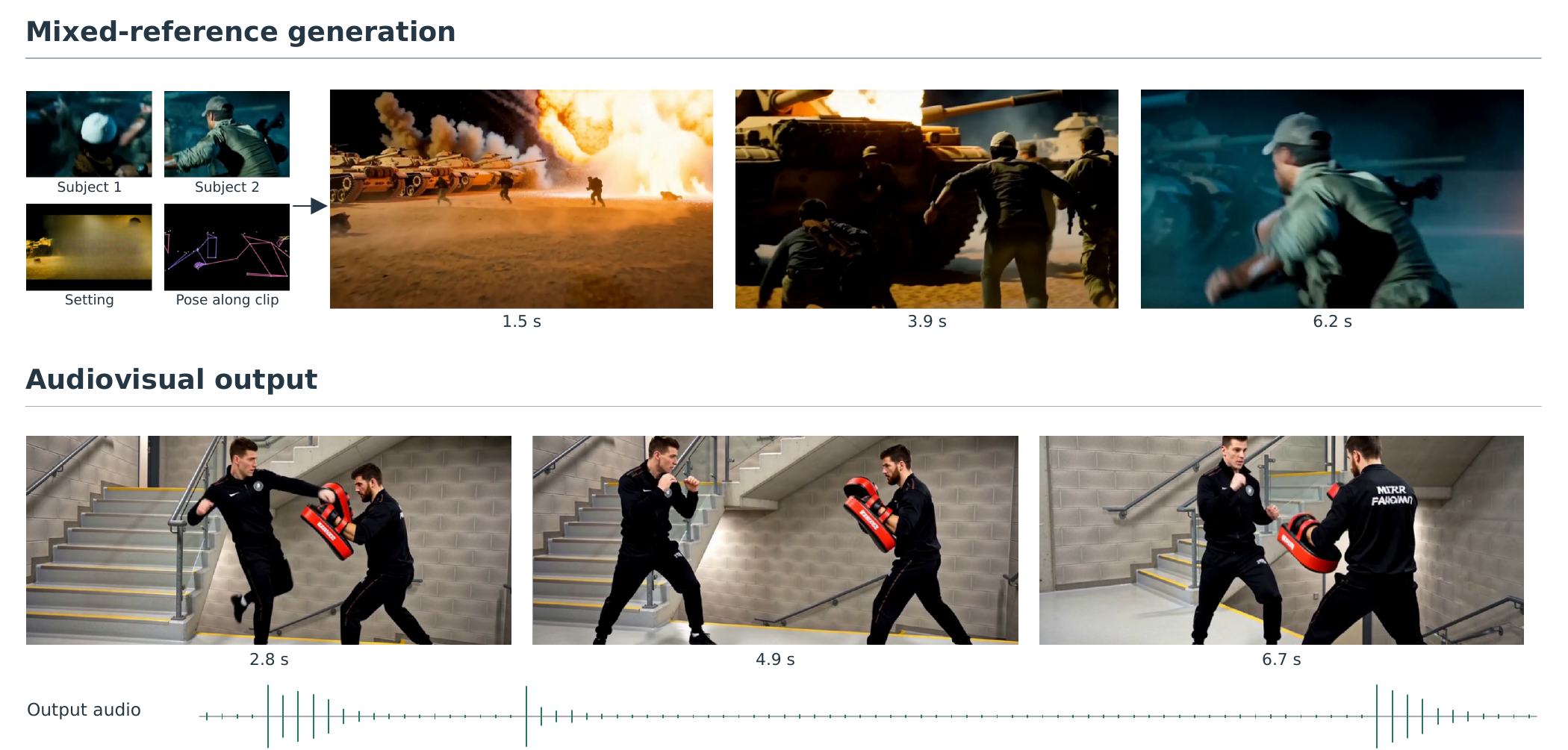}
\caption{\textbf{Qualitative multimodal generation.} Top: mixed-reference generation combining two subject portraits, a background plate, and an aligned pose sequence. Bottom: synchronized audiovisual generation with aligned output waveform.}
\label{fig:gallery}
\end{figure}

\begin{figure}[!htbp]
\centering
\includegraphics[width=\linewidth]{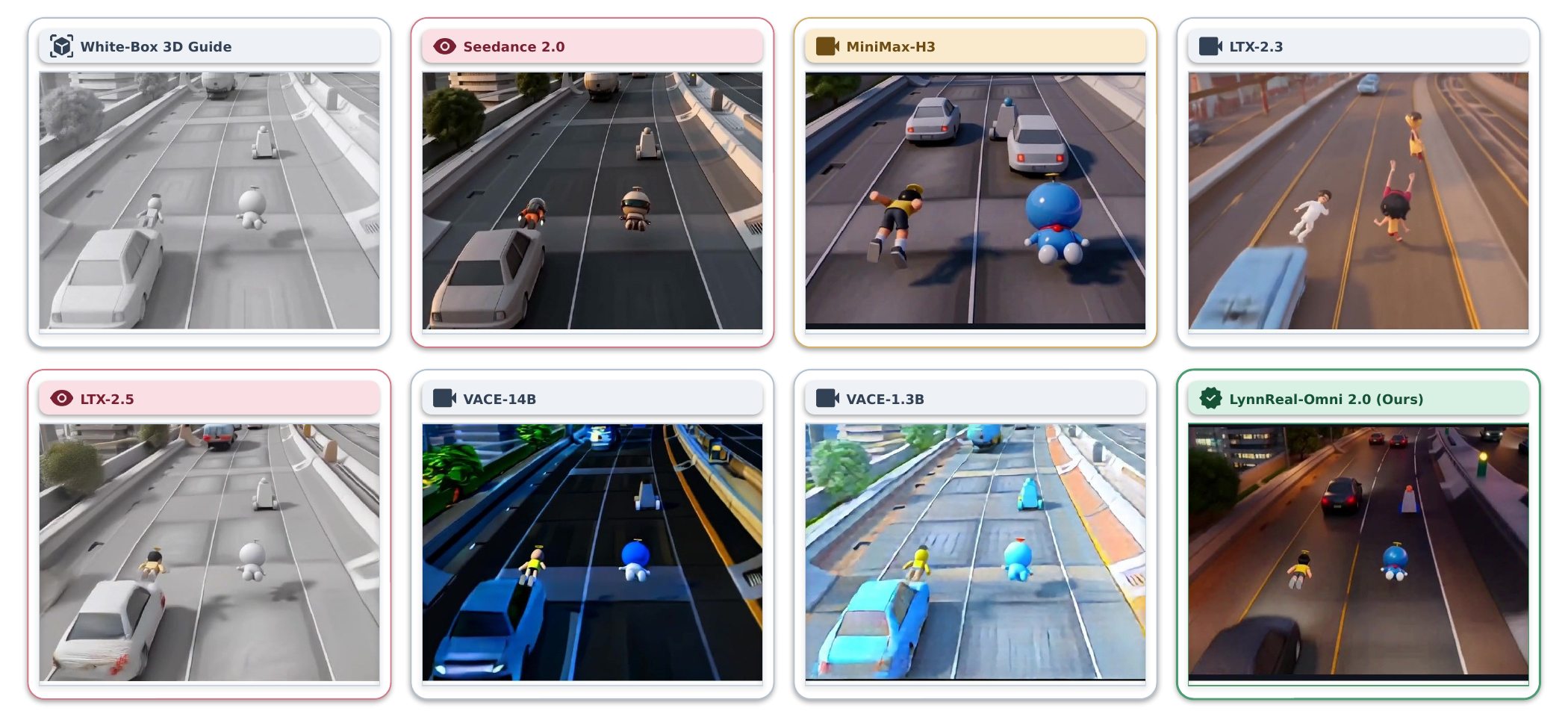}
\caption{\textbf{Eight-model white-box 3D control comparison at $t=1.8$\,s.} Under an identical white-box guide, \omni{} tracks the exact flight trajectory with natural dusk lighting and faithful costumes, avoiding the proxy leakage of Seedance 2.0 and LTX-2.5 as well as the over-saturation of VACE.}
\label{fig:whitebox-compare}
\end{figure}

\begin{figure}[!htbp]
\centering
\includegraphics[width=0.94\linewidth]{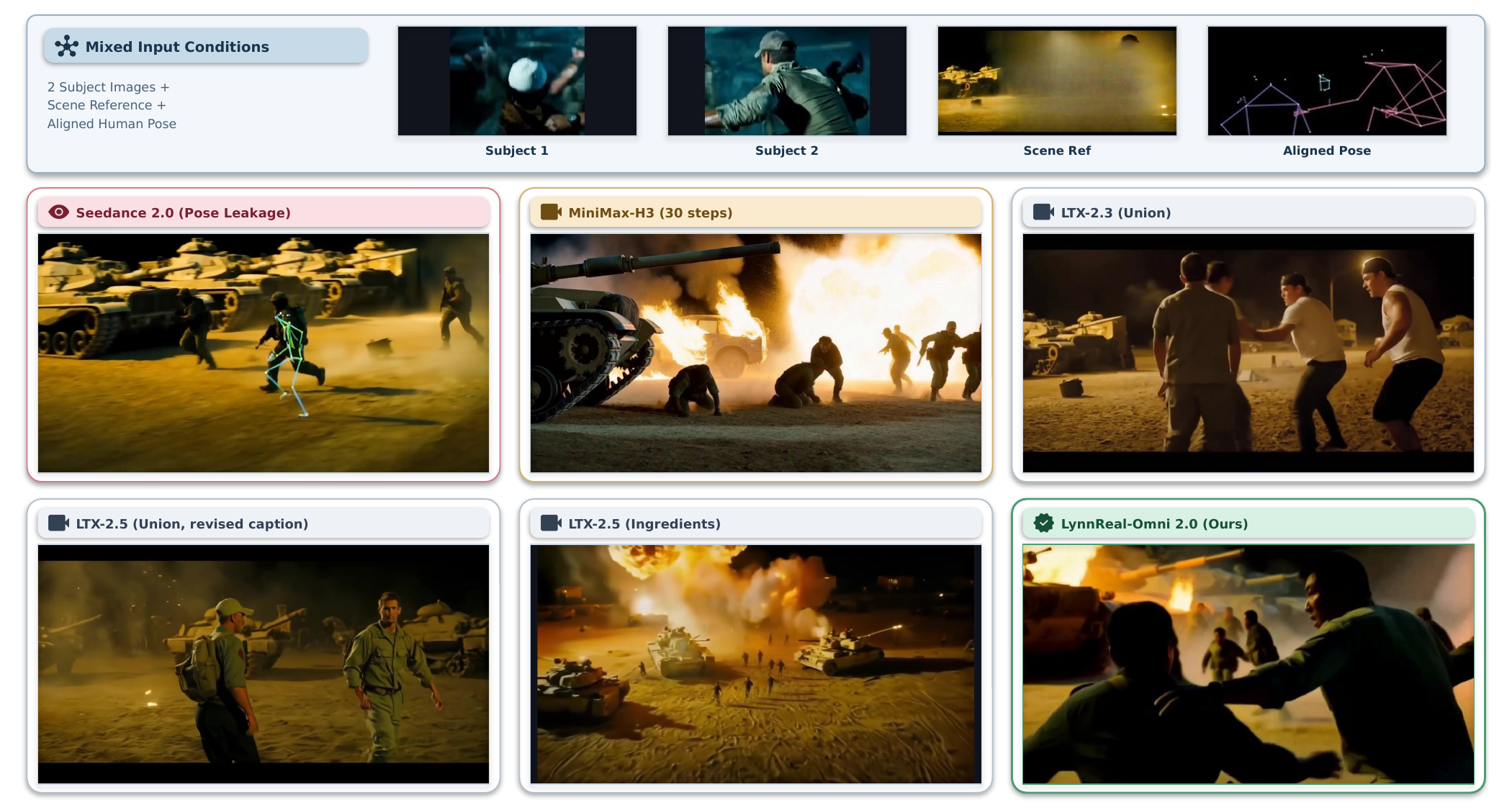}
\caption{\textbf{Six-model mixed-reference plus aligned-pose comparison at $t=2.6$\,s.} Given two subject images, a desert tank scene, and the synchronized current-frame human pose, \omni{} preserves subject identities, lighting, and exact pose action while eliminating the neon skeleton pose leakage seen in Seedance 2.0.}
\label{fig:mixed-compare}
\end{figure}

Figure~\ref{fig:gallery} demonstrates \omni{}'s unified multimodal synthesis across mixed-reference composition (two subjects + setting + aligned human pose) and synchronized audiovisual generation. Figure~\ref{fig:whitebox-compare} compares white-box 3D control across eight models at $t=1.8$\,s (White-Box input, Seedance 2.0, MiniMax-H3, LTX-2.3, LTX-2.5, VACE-14B, VACE-1.3B, and \omni{}): whereas Seedance 2.0 and LTX-2.5 leak gray proxy geometry and VACE exhibits harsh color distortion, \omni{} tracks the exact camera and flight trajectory with cinematic dusk lighting and clean character costumes. Similarly, Figure~\ref{fig:mixed-compare} compares six models on mixed-reference plus aligned-pose generation at $t=2.6$\,s, showing that \omni{} faithfully binds subjects, scene, and the current-frame pose without the glaring skeleton pose leakage exhibited by Seedance 2.0.

On native one-step 1080p refinement shown in Figure~\ref{fig:refine}, adding our adjacent-frame temporal region loss lifts moving-wrist local retention from \textbf{0.782 to 0.907}—compared to 0.690 for single-frame-only supervision— replacing faceted low-poly geometry with continuous skin texture in a single forward pass. Across the 24 source-disjoint UltraVideo~\citep{xue2025ultravideo} native-HD pairs, observation-supported correction reduces local detail error on all 24/24 pairs by a median of \textbf{8.7\%}.

\subsection{Native 1080p low-level restoration with 8-step DMD LoRA}
\label{sec:lowlevel-eval}
To verify that our unified DiT natively handles low-level video restoration without invoking the second-pass refiner, we evaluate 48-frame native $1920\times1080$ denoising and deblurring at 24\,fps using our \textbf{8-step DMD distilled LoRA}. Incorporating the 8-step DMD LoRA yields a pronounced improvement in both high-frequency detail recovery and structural fidelity over unadapted direct-reference rendering. We further compare maintaining frame-aligned video conditioning across all 8 denoising steps with 34,680 reference rows per step against dropping the reference stream after step 4 and finishing steps 5--8 with text-only conditioning from the same initial noise and schedule. Because the noise level at step 5 remains high at $\sigma \approx 0.923$, removing the aligned reference prematurely permits spatial layout, horizon lines, and object contours to drift.

\begin{table}[!htbp]
\centering\small
\caption{Native 1080p (48-frame, 24\,fps) denoising and deblurring with our 8-step DMD distilled LoRA. Y-PSNR (dB) is computed over all 48 frames and SSIM over 8 matched frames in original image coordinates.}
\label{tab:lowlevel}
\setlength{\tabcolsep}{5pt}
\begin{tabularx}{\linewidth}{@{}Xrrrrr@{}}
\toprule
 & \multicolumn{3}{c}{Y-PSNR (dB) $\uparrow$} & \multicolumn{2}{c}{SSIM $\uparrow$} \\
\cmidrule(lr){2-4}\cmidrule(l){5-6}
Restoration task & All 8-Step & Drop @ 4 & Gain & All 8-Step & Drop @ 4 \\
\midrule
Denoising · Lighthouse & \textbf{31.24} & 22.49 & \textbf{+8.75} & \textbf{0.907} & 0.700 \\
Denoising · Otter & \textbf{27.07} & 19.95 & \textbf{+7.12} & \textbf{0.839} & 0.621 \\
Deblurring · Firefighters & \textbf{23.57} & 17.45 & \textbf{+6.12} & \textbf{0.737} & 0.476 \\
Deblurring · Cow & \textbf{22.83} & 17.88 & \textbf{+4.95} & \textbf{0.744} & 0.573 \\
\midrule
Mean (4 cases) & \textbf{26.18} & 19.44 & \textbf{+6.74} & \textbf{0.807} & 0.593 \\
\bottomrule
\end{tabularx}
\end{table}

\begin{figure}[!htbp]
\centering
\includegraphics[width=0.98\linewidth]{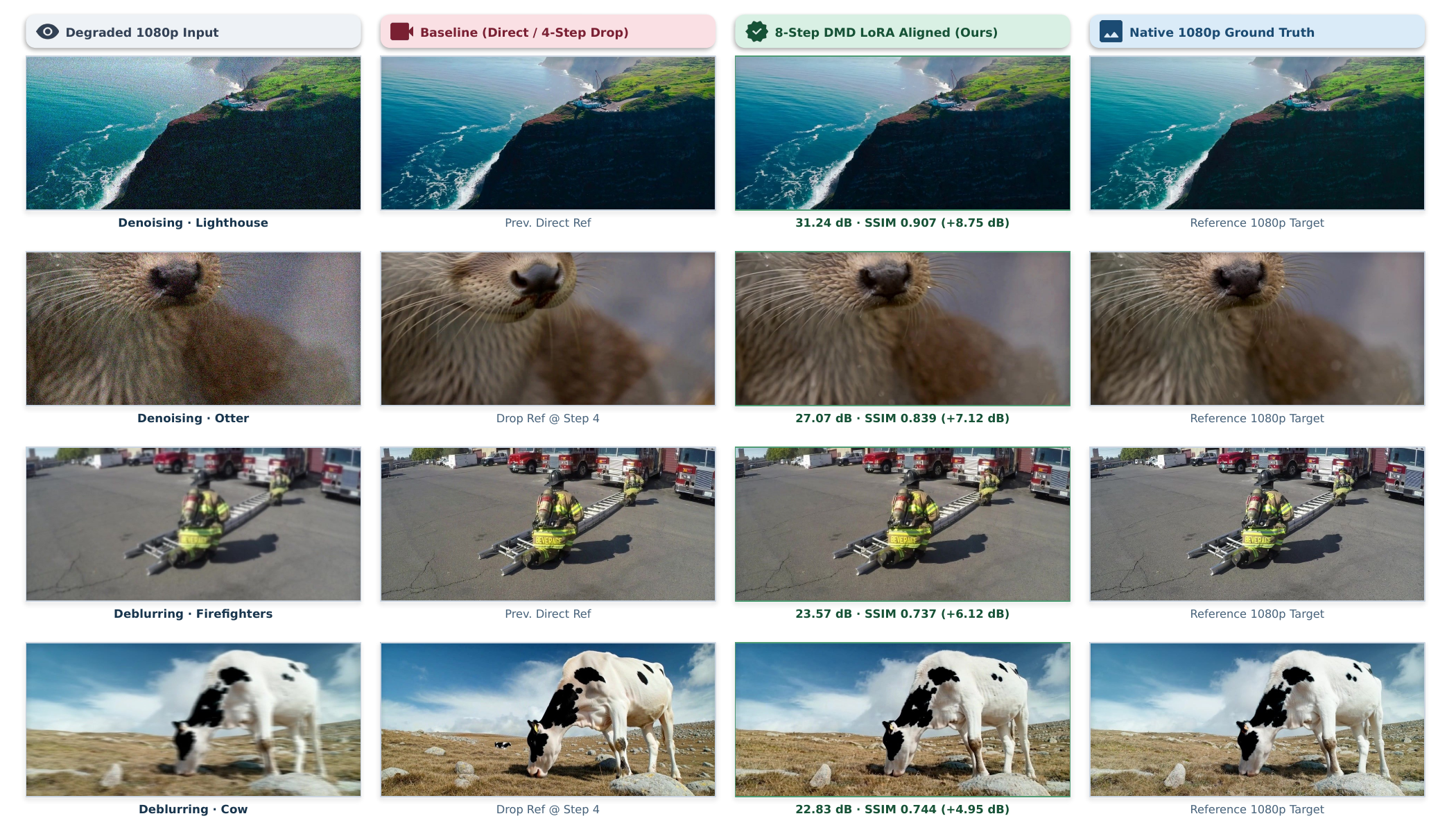}
\caption{\textbf{Native 1080p denoising and deblurring with our 8-step DMD distilled LoRA.} Maintaining frame-aligned conditioning across all 8 steps removes heavy sensor noise (top two rows) and motion/defocus blur (bottom two rows) while preserving exact spatial layout and fine texture, gaining +6.74\,dB average Y-PSNR over dropping reference after step 4.}
\label{fig:lowlevel}
\end{figure}

As summarized in Table~\ref{tab:lowlevel} and illustrated in Figure~\ref{fig:lowlevel}, full 8-step frame-aligned conditioning with the DMD LoRA outperforms 4-step reference dropping on every case, delivering an average luminance gain of \textbf{+6.74\,dB} Y-PSNR and lifting mean SSIM from 0.593 to \textbf{0.807}. On \emph{Lighthouse} denoising, flat-region high-frequency noise error plunges from 14.32 in the degraded input to \textbf{1.79} with full 8-step aligned conditioning, compared to 2.48 when dropping reference at step 4, while preserving coastline geometry, lighthouse structure, and ocean color tone. On \emph{Firefighters} deblurring, full 8-step aligned conditioning lowers ladder edge-gradient error from 39.43 to \textbf{29.84}, sharpening fine rungs and vehicle details in exact spatial registration with the ground truth. On \emph{Cow} deblurring, full 8-step conditioning visibly restores crisp coat boundaries and grass micro-texture relative to the blurred input. These results show that the 8-step DMD LoRA paired with full-trajectory aligned conditioning delivers strong native 1080p restoration in a single pass.

\subsection{Long-form film production and bounded-history streaming}
\label{sec:film-eval}
\emph{The Spare Battery} is a verified 120-second audiovisual assembly of 12 shots planned with Omni-Agent. Each shot uses the native first/last-keyframe route with 30 forward evaluations. The rendered delivery contains 2,880 frames and a 120-second audio track. Blind review confirms character and set consistency at 11/11 cuts and visible prop-state continuity across 8/11 cuts, with the remaining three cuts attributable to tight framing occlusion rather than identity drift. Three additional 60-second productions further demonstrate shot assembly and targeted retakes.

\begin{figure}[!htbp]
\centering
\includegraphics[width=\linewidth]{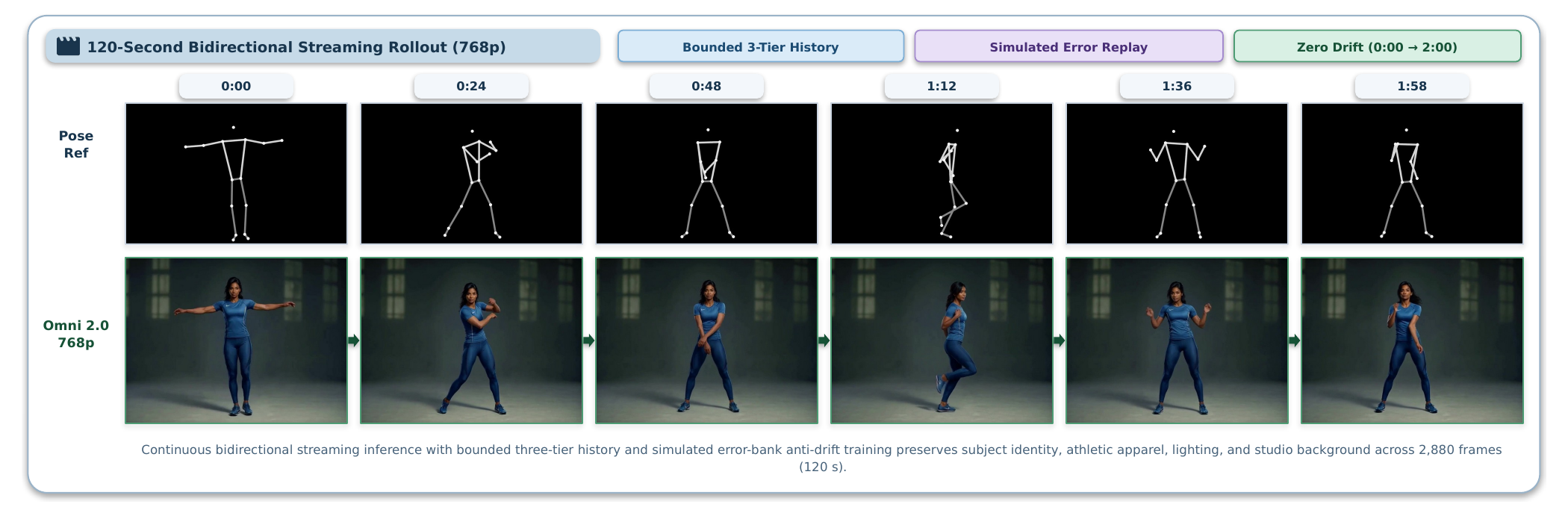}
\caption{\textbf{120-second native 768p bidirectional streaming rollout.} Six chronological checkpoints ($0{:}00$--$1{:}58$) pairing the input pose reference (top) with our continuous streaming generation (bottom). Bounded three-tier history combined with simulated error-bank anti-drift training prevents identity, lighting, and background drift over 2,880 frames.}
\label{fig:streaming-120s}
\end{figure}

Separately, in continuous single-scene streaming, a 43-chunk 720-frame rollout at 720p using 4 forwards per chunk runs in 144.16--151.67\,s on one H100 within a constant 77.23\,GiB memory envelope, confirming bounded-cost intra-scene continuation. Furthermore, Figure~\ref{fig:streaming-120s} showcases a full \textbf{120-second, 2,880-frame native 768p pose-guided bidirectional streaming rollout} trained with bounded three-tier history and simulated error-bank replay: from $0{:}00$ to $1{:}58$, the dancer maintains consistent facial identity, athletic apparel details, studio lighting, and background geometry with exact pose tracking and zero cumulative drift.

\subsection{Immersive stereoscopic video generation}
\label{sec:stereo-eval}
\begin{figure}[!htbp]
\centering
\includegraphics[width=0.98\linewidth]{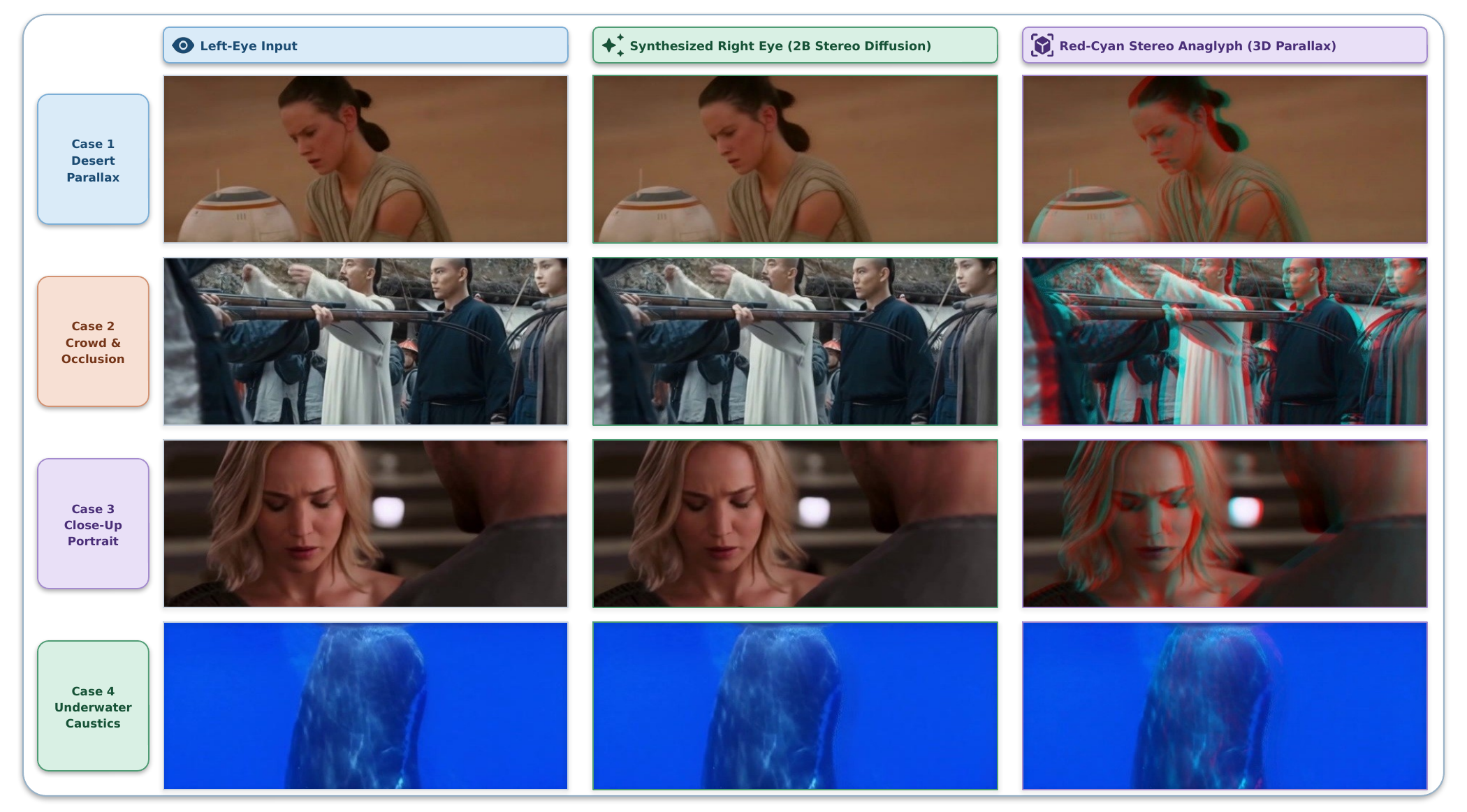}
\caption{\textbf{Immersive stereoscopic video generation via our 2B stereo diffusion model.} Each row shows the monocular left-eye input (left), the synthesized right-eye view (middle), and the resulting red-cyan stereo anaglyph (right) across four diverse depth and occlusion scenes, demonstrating coherent binocular parallax and clean disocclusion completion.}
\label{fig:stereo-immersive}
\end{figure}

Figure~\ref{fig:stereo-immersive} illustrates representative binocular video outputs synthesized by our 2B stereoscopic video diffusion model across four challenging depth scenarios: foreground character-and-droid parallax in an open desert, dense multi-person crowd occlusion with thin foreground poles, close-up human portraiture with sharp foreground shoulder parallax, and underwater volumetric caustics. Across all four cases, the synthesized right-eye views maintain faithful photometric and identity consistency with the left-eye input while cleanly completing disoccluded regions along foreground silhouettes. The accompanying red-cyan stereo anaglyphs confirm smooth, physically plausible binocular disparity with clean foreground-to-background depth layering and no visible double-edge rivalry along sharp occlusion boundaries, delivering comfortable stereoscopic depth perception for XR and VR headsets as well as 3D displays.

\section{Discussion and Conclusion}
\label{sec:conclusion}

We have presented \textbf{\omni{}}, a unified multimodal video production system bridging visual-generation-enhanced agentic direction in \textbf{Omni-Director}, unified multimodal audiovisual rendering in \textbf{Omni-Base}, unified few-step distillation, native one-step 1080p structural refinement in \textbf{Omni-Refiner}, and real-time deployment in \textbf{Omni-Flash}. By integrating visual reasoning, multimodal rendering, low-level restoration, high-resolution repair, and multi-minute storytelling under one interface, \omni{} aligns them around explicit, inspectable state representations and a shared latent contract.

\paragraph{Balancing structural control, low-level fidelity, and generative autonomy.}
Across our quantitative benchmarks and controlled ablations, four architectural principles emerge clearly. First, training stability in unified multimodal DiTs requires preventing aligned controls from collapsing text-driven motion synthesis: positive rotary temporal offsets $\Delta>0$ and binary loss masks isolate control tokens so raw pose skeletons and gray white-box proxies never bleed into RGB outputs, slashing WorldDraft leakage to 18.77 and eliminating the neon skeleton leakage seen in Seedance 2.0, while a T2V-anchored task mixture with inverse-CFG training preserves rich motion dynamics under single-pass inference. Second, frame-uniform flow losses systematically under-supervise small foreground anatomy; adding paired Reference-DINO bounding-box supervision during flow training and on-policy motion-region DMD during few-step distillation directly strengthens hand fidelity, reference binding, and temporal person persistence. Third, incorporating native super-resolution, denoising, and deblurring alongside video editing mitigates the background texture drift and over-sharpening artifacts observed in 1.0, delivers +6.74\,dB average Y-PSNR on native 1080p restoration with our 8-step DMD LoRA, and equips the backbone with a strong high-frequency inverse-mapping prior that benefits second-pass refinement. Fourth, separating 756p draft generation from one-step native 1080p endpoint repair via Omni-Refiner avoids the prohibitive compute of multi-step HD diffusion while actively correcting white-box, pose, wrist, and general structural defects, raising moving-wrist retention from 0.782 to 0.907 in a single forward pass.

\paragraph{From multi-GPU clusters to interactive laptop workflows.}
Practical long-form production depends as much on iteration latency and memory footprint as on peak offline quality. By combining 42-block spatially subsampled middle-stack compression, 3-step distilled LoRA adaptation, and a 26-block Light-VAE decoder, Omni-Flash achieves 0.479\,s end-to-end latency on a single H100—$1.9\times$ faster than 24\,fps playback— enabling interactive preview loops during agentic direction. At the workstation and laptop tier, aligning Omni-Director's 27B backbone directly as the DiT's shared text encoder to replace the standalone 66.7\,GB Qwen-VL encoder removes redundant visual-language residency so both the director and renderer fit comfortably within 64--96\,GB unified memory.

\paragraph{Limitations and future directions.}
Several engineering frontiers remain open. Further scaling end-to-end joint inference benchmarks for the shared Omni-Director text encoder on unified-memory laptops, expanding camera-trajectory editing training coverage to strengthen OpenVE camera control, and extending verifiable RLOO rewards from shot-level prop continuity to multi-minute narrative pacing and audio-visual beat alignment alongside scaling our 2B stereoscopic video diffusion model for higher-resolution binocular synthesis and immersive 3D display playback, represent the most promising next steps toward fully autonomous, cinema-grade visual world creation.

\section{Contributors}
\label{sec:contributors}
\noindent\textbf{Project leads:} Xiaofeng Mao\textsuperscript{1,2,4}, Shaohao Rui\textsuperscript{1,2,3}.

\smallskip
\noindent\textbf{Core contributors (equal contribution):} Xiaofeng Mao\textsuperscript{1,2,4}, Peijia Lin\textsuperscript{1,2}, Shaohao Rui\textsuperscript{1,2,3}, Yibo Zhang\textsuperscript{1,2}, Ruiyu Yan\textsuperscript{1}.

\smallskip
\noindent\textbf{Corresponding author:} Weijie Ma\textsuperscript{1,2,4}.

\smallskip
\noindent\textbf{Affiliations:} \textsuperscript{1}LynnReal AI; \textsuperscript{2}Shanghai Innovation Institute; \textsuperscript{3}Shanghai Jiao Tong University; \textsuperscript{4}Fudan University.

\clearpage
\appendix
\section{Guidance and task mixture diagnostics}
\label{app:mixtures}
Appropriately elevating the text-to-video (T2V) sampling probability serves as a generative anchor across the shared transformer weights, stabilizing unified multimodal training and preventing frame-aligned conditional lanes from collapsing free-form motion dynamics or introducing optimization instability. Each 180-update arm draws 720 microbatches per seed. Sixty-four source clips are available per task. A task's source pool is exhausted before its sources repeat. The held-out evaluation set comprises 100 paired test cases balanced across tasks. We pair the same source across arms and aggregate its available seed results. The paired source set is computed independently for each metric and contrast.

\begin{table}[!htbp]
\centering\small
\caption{Training CFG 1 versus CFG 3 at a fixed 60\% T2V share.}
\begin{tabularx}{\linewidth}{@{}Xrr@{}}
\toprule Metric & Baseline & Variant \\
\midrule
First-segment CLIP $\uparrow$ & 0.2939 & 0.2989 \\
Full-text CLIP $\uparrow$ & 0.2637 & 0.2660 \\
Global DINO distance $\downarrow$ & 0.4470 & 0.4397 \\
Global LPIPS $\downarrow$ & 0.5242 & 0.5190 \\
ROI DINO distance $\downarrow$ & 0.5516 & 0.5501 \\
Reference DINO $\uparrow$ & 0.4009 & 0.4096 \\
Motion-energy log error $\downarrow$ & 0.6083 & 0.4900 \\
Temporal DINO $\uparrow$ & 0.9027 & 0.9080 \\
Body-detection drop $\downarrow$ & 0.3457 & 0.3434 \\
Keypoint recall $\uparrow$ & 0.5940 & 0.6044 \\
GT ArcFace $\uparrow$ & 0.3854 & 0.4119 \\
Temporal ArcFace $\uparrow$ & 0.6991 & 0.7434 \\
Face-detection drop $\downarrow$ & 0.3029 & 0.2404 \\
\bottomrule
\end{tabularx}
\end{table}

\begin{table}[!htbp]
\centering\small
\caption{T2V share 25\% versus 60\% at training CFG 3.}
\begin{tabularx}{\linewidth}{@{}Xrr@{}}
\toprule Metric & Baseline & Variant \\
\midrule
First-segment CLIP $\uparrow$ & 0.2986 & 0.2989 \\
Global DINO distance $\downarrow$ & 0.4414 & 0.4397 \\
Global LPIPS $\downarrow$ & 0.5197 & 0.5190 \\
Motion-energy log error $\downarrow$ & 0.5287 & 0.4900 \\
Body-detection drop $\downarrow$ & 0.3589 & 0.3434 \\
Keypoint recall $\uparrow$ & 0.5984 & 0.6044 \\
Matched-pose error $\downarrow$ & 0.1557 & 0.1419 \\
Limb-length error $\downarrow$ & 0.3181 & 0.3166 \\
GT ArcFace $\uparrow$ & 0.4017 & 0.4036 \\
Face-detection drop $\downarrow$ & 0.2462 & 0.2404 \\
\bottomrule
\end{tabularx}
\end{table}

\clearpage
\section{Light-VAE and inference ablations}
\label{app:runtime}
We summarize the identical-latent decoder comparison and matched H100 runtime scaling in Tables~\ref{tab:codec-archive} and \ref{tab:speed-archive}. The latent grid is fixed in the decoder comparison. The resolution and duration scaling instead measures the complete warm generation and codec path. In the first test the student wall time is about $1.38\times$ faster for all three workloads. The 124-frame clip includes spatial tiling. Its temporal-difference MAE is 0.005816 for the teacher, 0.005926 for the student with native tiles, and 0.006059 for the student with adaptive tiles.

\begin{table}[!ht]
\centering\small
\caption{Decoder fidelity and latency from identical latents. Teacher and student have 36 and 26 blocks.}
\label{tab:codec-archive}
\begin{tabularx}{\linewidth}{@{}Xrrrr@{}}
\toprule Input & Teacher PSNR & Student PSNR & Teacher ms & Student ms \\
\midrule
High-resolution image & 27.17 & 29.95 & 603 & 438 \\
Motion clip (22 frames) & 40.380 & 40.394 & 883 & 640 \\
Clay clip (124 frames) & 35.574 & 35.463 & 6,089 & 4,408 \\
\bottomrule
\end{tabularx}
\end{table}

\begin{table}[!ht]
\centering\small
\caption{Warm H100 generation and decoding at the matched resolution and clip lengths. Standard uses four DiT forwards and Flash uses three.}
\label{tab:speed-archive}
\begin{tabularx}{\linewidth}{@{}Xrrrrr@{}}
\toprule Canvas / duration & Standard s & Flash s & Ratio & Standard GiB & Flash GiB \\
\midrule
540p / 22 frames & 0.959 & 0.479 & $2.00\times$ & 53.9 & 46.4 \\
768p / 5 s & 20.514 & 7.661 & $2.68\times$ & 58.0 & 49.9 \\
768p / 10 s & 61.490 & 20.763 & $2.96\times$ & 63.0 & 54.4 \\
768p / 15 s & 122.920 & 40.362 & $3.05\times$ & 68.1 & 58.9 \\
\bottomrule
\end{tabularx}
\end{table}

\begin{table}[!ht]
\centering\small
\caption{Auxiliary decoder loss weights. The base teacher reconstruction uses $L_1+5L_2^2$.}
\label{tab:dec-weights}
\begin{tabularx}{\linewidth}{@{}XrXr@{}}
\toprule Spatial loss & Weight & Temporal / feature loss & Weight \\
\midrule
Multiscale pyramid & 0.25 & Temporal difference & 0.20 \\
Spatial gradient & 0.10 & Temporal acceleration & 0.05 \\
High-pass residual & 0.15 & Temporal phase & 0.10 \\
Haar wavelet bands & 0.10 & Decoder features & 0.20 \\
Wavelet energy & 0.02 & DINOv2 features & 0.05 \\
Patch boundary & 0.20 & Encoder consistency & 0.01 \\
Tile boundary & 1.50 & & \\
Spatial phase & 0.05 & & \\
SSIM & 0.10 & & \\
\bottomrule
\end{tabularx}
\end{table}

\clearpage
\section{Model release and additional evaluations}
\label{app:identity}
Omni-Base denotes our 32B unified multimodal diffusion model, and Omni-Flash denotes the companion 27B 42-block accelerated model. The regional repair study fixes the first-pass draft and compares the starting refiner, a single-frame-loss continuation, and the Temporal-Region Loss refiner. Both branches use the same selected crop and historical visual anchor for retention. The Flash validation uses a separate three-forward adapter.

\FloatBarrier
\bibliographystyle{plainnat}
\bibliography{references}
\end{document}